\documentclass[11pt]{article}
\usepackage{flowmap_preprint}

\graphicspath{{figures/}}

\newcommand{\R}{\mathbb{R}}
\newcommand{\E}{\mathbb{E}}
\newcommand{\Wtwo}{W_2^2}
\newcommand{\WN}{W_{\mathcal{N},2}^2}
\newcommand{\dfid}{\Delta\mathrm{FID}}
\newcommand{\codim}{D - d}
\newcommand{\sg}{\operatorname{sg}}
\DeclareMathOperator{\Lip}{Lip}
\DeclareMathOperator{\dist}{dist}
\DeclareMathOperator{\asinh}{asinh}
\DeclareMathOperator{\Var}{Var}
\DeclareMathOperator{\Cov}{Cov}

\newcommand{\TableNeuralCodim}{%
\begin{table}[htbp]\centering\footnotesize
\setlength{\tabcolsep}{4.2pt}
\caption{\textbf{Changing ambient dimension.} Full minus baseline at $d=4$ and $\lambda=0.15$. Errors are paired standard errors over five seeds. Arrows compare baseline to full. The reverse Jacobian norm averages 16 data points per seed.}
\label{tab:neural_codim}
\resizebox{\textwidth}{!}{\begin{tabular}{@{}rrrrrrrrr@{}}
\toprule
$D$ & $\codim$ & $W_{\mathcal{N},2}^2$ (base) & $W_{\mathcal{N},2}^2$ (full) & $\Delta W_{\mathcal{N},2}^2$ ($\pm$s.e.) & $\Delta B_T^2$ & $\Delta B_N^2$ & Data $\|DH\|_{\mathrm{op}}$ & Data inv.\ ($\downarrow$)\\
\midrule
4 & 0 & $0.131$ & $0.127$ & $-0.003\pm0.006$ & $-0.004$ & $+0.0000$ & $0.38\!\to\!1.03$ & $1.004\!\to\!0.156$\\
8 & 4 & $0.184$ & $0.140$ & $-0.045\pm0.006$ & $-0.044$ & $-0.0012$ & $8.50\!\to\!10.93$ & $1.294\!\to\!0.277$\\
16 & 12 & $0.188$ & $0.251$ & $+0.063\pm0.004$ & $+0.062$ & $+0.0002$ & $9.26\!\to\!9.94$ & $1.382\!\to\!0.469$\\
32 & 28 & $0.192$ & $0.402$ & $+0.210\pm0.012$ & $+0.210$ & $+0.0015$ & $6.80\!\to\!7.32$ & $1.215\!\to\!0.586$\\
64 & 60 & $1.362$ & $1.570$ & $+0.208\pm0.007$ & $-0.031$ & $+0.2395$ & $3.39\!\to\!3.43$ & $0.402\!\to\!0.288$\\
\bottomrule
\end{tabular}}
\end{table}}

\newcommand{\TableCifarMain}{%
\begin{table}[htbp]\centering\footnotesize
\setlength{\tabcolsep}{4.4pt}
\caption{\textbf{Earlier CIFAR-10 sweep.} Eight-step PSNR uses decoded autoencoder reconstructions as targets. Rows marked with two seeds give sample standard deviations for FID and paired differences. Other entries use one training seed. Each difference uses the matching baseline seed, so it can differ from subtraction of displayed means.}
\label{tab:cifar_main}
\resizebox{\textwidth}{!}{\begin{tabular}{@{}llrrrrr@{}}
\toprule
Backbone / Protocol ($m$) & Arm & Decode-FID ($\downarrow$) & $\dfid$ & Recall ($\uparrow$) & Noise $R_Z$ ($\downarrow$) & AE-Ref.\ PSNR (dB)\\
\midrule
\texttt{SongUNet} 256k ($m{=}64$) & baseline (2 seeds) & $108.13 \pm 2.81$ & --- & $1.48\%$ & $0.919$ & $15.21$\\
\texttt{SongUNet} 256k ($m{=}64$) & full ($\lambda{=}0.05$) (2 seeds) & $107.20 \pm 1.01$ & $-0.93 \pm 1.80$ & $2.23\%$ & $0.436$ & $26.47$\\
\texttt{SongUNet} 256k ($m{=}128$) & baseline & $127.38$ & --- & $4.44\%$ & $0.912$ & $18.20$\\
\texttt{SongUNet} 256k ($m{=}128$) & full ($\lambda{=}0.05$) & $112.99$ & $-14.39$ & $4.80\%$ & $0.482$ & $33.93$\\
\texttt{SongUNet} 256k ($m{=}256$) & baseline & $113.56$ & --- & $9.18\%$ & $0.906$ & $18.18$\\
\texttt{SongUNet} 256k ($m{=}256$) & full ($\lambda{=}0.05$) & $108.96$ & $-4.59$ & $5.02\%$ & $0.440$ & $32.18$\\
\midrule
\texttt{SongUNet} 256k ($m{=}512$) & baseline (2 seeds) & $121.05 \pm 0.80$ & --- & $3.42\%$ & $0.858$ & $21.31$\\
\texttt{SongUNet} 256k ($m{=}512$) & full ($\lambda{=}0.01$) & $120.55$ & $+0.06$ & $3.96\%$ & $0.784$ & $25.34$\\
\texttt{SongUNet} 256k ($m{=}512$) & full ($\lambda{=}0.05$, 2 seeds) & $125.01 \pm 0.20$ & $+3.95 \pm 1.00$ & $2.00\%$ & $0.458$ & $28.36$\\
\texttt{SongUNet} 256k ($m{=}512$) & full ($\lambda{=}0.25$) & $157.96$ & $+37.47$ & $0.30\%$ & $0.085$ & $31.76$\\
\texttt{SongUNet} 256k ($m{=}512$) & Gram ($\lambda{=}0.05$, 2 seeds) & $118.59 \pm 0.00$ & $-2.46 \pm 0.80$ & $3.64\%$ & $0.629$ & $28.13$\\
\texttt{SongUNet} 256k ($m{=}512$) & state-weighted ($\lambda{=}0.05$) & $124.42$ & $+3.93$ & $3.06\%$ & $0.590$ & $26.45$\\
\texttt{SongUNet} 256k ($m{=}512$) & jacfrob control ($\lambda{=}0.05$) & $139.12$ & $+18.63$ & $1.40\%$ & $0.658$ & $22.60$\\
\midrule
\texttt{MFDiT} 128k+aug ($m{=}64$) & baseline & $151.47$ & --- & $0.84\%$ & $0.435$ & $13.52$\\
\texttt{MFDiT} 128k+aug ($m{=}64$) & full ($\lambda{=}0.05$) & $159.32$ & $+7.86$ & $0.12\%$ & $0.325$ & $17.98$\\
\texttt{MFDiT} 128k+aug ($m{=}512$) & baseline & $180.29$ & --- & $0.04\%$ & $1.026$ & $14.05$\\
\texttt{MFDiT} 128k+aug ($m{=}512$) & full ($\lambda{=}0.05$) & $209.17$ & $+28.88$ & $0.14\%$ & $0.583$ & $22.16$\\
\texttt{MFDiT} 256k no-aug ($m{=}64$) & baseline & $178.09$ & --- & $0.02\%$ & $0.231$ & $16.02$\\
\texttt{MFDiT} 256k no-aug ($m{=}64$) & full ($\lambda{=}0.05$) & $179.37$ & $+1.29$ & $1.66\%$ & $1.194$ & $14.71$\\
\texttt{MFDiT} 256k no-aug ($m{=}512$) & baseline & $220.00$ & --- & $0.00\%$ & $0.730$ & $19.05$\\
\texttt{MFDiT} 256k no-aug ($m{=}512$) & full ($\lambda{=}0.05$) & $173.11$ & $-46.89$ & $0.36\%$ & $0.761$ & $15.27$\\
\bottomrule
\end{tabular}}
\end{table}}

\newcommand{\TableTheoremMatrix}{%
\begin{table}[htbp]\centering\footnotesize
\setlength{\tabcolsep}{4.2pt}
\caption{\textbf{Dense Gaussian optimization.} $D=16$, $d=4$, $\varepsilon=0.05$. Errors are maxima over three starts per setting. At $\lambda=0$ the algorithm chooses the capped inverse with the smallest recovery error among ties.}
\label{tab:thm_matrix}
\resizebox{\textwidth}{!}{\begin{tabular}{@{}lrrrrrr@{}}
\toprule
Condition ($\lambda,\,L$) & $\|BP_N\|_{\mathrm{op}}$ & Theory $\kappa^\star$ & $|\kappa_{\mathrm{num}}-\kappa^\star|$ & Theory $W_{2,\star}^2$ & $|W_{2,\mathrm{num}}^2-W_{2,\star}^2|$ & Round-trip $C_{\mathrm{num}}$\\
\midrule
Unconstrained ($1.0,\,\infty$) & $20.00$ & $0.05000$ & \texttt{3.99e-11} & $0.00000$ & \texttt{1.78e-15} & \texttt{1.61e-28}\\
Bounded ($0,\,4.0$) & $4.00$ & $0.05000$ & \texttt{1.39e-17} & $0.00000$ & \texttt{1.78e-15} & $7.68000$\\
Bounded ($0.003,\,4.0$) & $4.00$ & $0.05916$ & \texttt{3.47e-17} & $0.00101$ & \texttt{2.12e-15} & $6.99260$\\
Bounded ($0.01,\,4.0$) & $4.00$ & $0.07759$ & \texttt{2.78e-17} & $0.00913$ & \texttt{2.09e-15} & $5.70749$\\
Bounded ($0.03,\,4.0$) & $4.00$ & $0.11486$ & \texttt{4.16e-17} & $0.05049$ & \texttt{1.46e-15} & $3.50621$\\
Bounded ($0.1,\,4.0$) & $4.00$ & $0.17308$ & \texttt{5.55e-17} & $0.18178$ & \texttt{5.55e-16} & $1.13609$\\
Bounded ($0.3,\,4.0$) & $4.00$ & $0.21552$ & \texttt{8.33e-17} & $0.32875$ & \texttt{4.77e-15} & $0.22830$\\
Bounded ($1,\,4.0$) & $4.00$ & $0.23824$ & \texttt{1.11e-16} & $0.42519$ & \texttt{1.61e-15} & $0.02657$\\
Bounded ($3,\,4.0$) & $4.00$ & $0.24592$ & \texttt{8.33e-17} & $0.46061$ & \texttt{2.11e-15} & $0.00320$\\
\bottomrule
\end{tabular}}
\end{table}}

\newcommand{\TableExactSVDAudit}{%
\begin{table}[htbp]\centering\footnotesize
\setlength{\tabcolsep}{4.0pt}
\caption{\textbf{Estimator check on earlier, non-EMA networks.} Each row averages six inputs per distribution. Subspace-30 estimates the smallest forward singular value. The three rightmost columns report local spectral norms of the reverse Jacobian. Both transformer checkpoints use the longer, unaugmented protocol.}
\label{tab:svd_audit}
\resizebox{\textwidth}{!}{\begin{tabular}{@{}lrrrrrrr@{}}
\toprule
Checkpoint ($m$) & Exact $\sigma_{\min}$ & Exact $q_{10}$ & Subspace-30 & Exact $\sigma_1$ & $\|DH(x_{\mathrm{data}})\|$ & $\|DH(G(z))\|$ & $\|DH(\text{noise})\|$\\
\midrule
\texttt{unet\_c1\_base\_s1} ($64$) & $0.0409$ & $0.1036$ & $0.2334$ & $4.81$ & $1.34$ & $1.39$ & $1.30$\\
\texttt{unet\_c1\_rev\_s1} ($64$) & $0.1036$ & $0.1695$ & $0.3087$ & $6.05$ & $4.04$ & $4.01$ & $2.42$\\
\texttt{unet\_c4\_base\_s1} ($256$) & $0.0010$ & $0.0510$ & $0.3511$ & $7.17$ & $1.87$ & $1.88$ & $1.82$\\
\texttt{unet\_c4\_rev\_s1} ($256$) & $0.0662$ & $0.1900$ & $0.4635$ & $7.44$ & $3.95$ & $3.94$ & $2.99$\\
\texttt{unet\_c8\_base\_s1} ($512$) & $0.0005$ & $0.0593$ & $0.4562$ & $10.45$ & $2.07$ & $2.10$ & $2.01$\\
\texttt{unet\_c8\_rev\_l0.01\_s1} ($512$) & $0.0004$ & $0.0648$ & $0.4727$ & $10.42$ & $2.22$ & $2.27$ & $2.10$\\
\texttt{unet\_c8\_rev\_s1} ($512$) & $0.0244$ & $0.1554$ & $0.5271$ & $10.18$ & $2.88$ & $2.95$ & $2.59$\\
\texttt{unet\_c8\_rev\_l0.25\_s1} ($512$) & $0.3581$ & $0.4662$ & $0.6543$ & $8.27$ & $2.48$ & $2.46$ & $2.29$\\
\texttt{unet\_c8\_soft\_s1} ($512$) & $0.0007$ & $0.0752$ & $0.5066$ & $10.53$ & $2.55$ & $2.55$ & $2.44$\\
\texttt{unet\_c8\_jac\_s1} ($512$) & $0.0428$ & $0.1990$ & $0.5008$ & $8.63$ & $1.82$ & $1.84$ & $1.77$\\
\texttt{dit\_c8\_base\_s1} ($512$) & $0.1284$ & $0.4479$ & $0.3710$ & $2.34$ & $2.71$ & $2.06$ & $1.84$\\
\texttt{dit\_c8\_rev\_s1} ($512$) & $0.0027$ & $0.2127$ & $0.5034$ & $5.77$ & $4.37$ & $2.75$ & $2.02$\\
\bottomrule
\end{tabular}}
\end{table}}

\newcommand{\TableIntrinsic}{%
\begin{table}[htbp]\centering\small
\caption{\textbf{Fixed architecture and $D=32$.} Changes in Gaussian-fit error relative to baseline are means $\pm$ paired standard errors over seeds 0--4. The last columns give data-cycle errors. Both penalties use $\lambda=0.15$.}\label{tab:Intrinsic}
\begin{tabular*}{\linewidth}{@{\extracolsep{\fill}}lrrrrrr@{}}\toprule
$d$ & $D-d$ & Base & $\Delta\WN$ full & $\Delta\WN$ Gram-2 & $R_X$ full & $R_X$ Gram-2\\\midrule
2 & 30 & 0.164 & $+0.108\pm0.009$ & $+0.053\pm0.003$ & 0.798 & 0.797\\
4 & 28 & 0.192 & $+0.210\pm0.012$ & $+0.109\pm0.006$ & 0.586 & 0.588\\
8 & 24 & 0.379 & $+0.369\pm0.033$ & $+0.176\pm0.018$ & 0.345 & 0.384\\
16 & 16 & 1.302 & $+0.574\pm0.020$ & $+0.277\pm0.015$ & 0.249 & 0.249\\
24 & 8 & 1.983 & $-0.240\pm0.034$ & $-0.268\pm0.024$ & 0.220 & 0.236\\
32 & 0 & 2.379 & $-0.597\pm0.009$ & $-0.407\pm0.010$ & 0.229 & 0.241\\
\bottomrule\end{tabular*}
\end{table}}

\newcommand{\TableControls}{%
\begin{table}[htbp]\centering\small
\caption{\textbf{Residual controls at $D=32$, $d=4$.} Means over seeds 0--4. The middle block separates direction from magnitude. The last block changes the metric or the intervals supervised. Lower is better in each column.}\label{tab:Controls}
\begin{tabular*}{\linewidth}{@{\extracolsep{\fill}}lrrrrr@{}}\toprule
Objective & $\WN$ & $B_T^2$ & $B_N^2$ & $R_X$ & $R_Z$\\\midrule
Baseline & 0.1919 & 0.1665 & 0.0204 & 1.2148 & 1.0472\\
Full & 0.4020 & 0.3767 & 0.0219 & 0.5857 & 0.8400\\
Half full & 0.2850 & 0.2627 & 0.0192 & 0.7405 & 0.8970\\
State & 0.2750 & 0.2467 & 0.0245 & 0.6403 & 0.8653\\
Gram-1 & 0.2493 & 0.2309 & 0.0153 & 0.6975 & 0.9749\\
Gram-2 & 0.3005 & 0.2847 & 0.0130 & 0.5882 & 0.9587\\
\midrule
Rotated Gram-2 & 0.2753 & 0.2541 & 0.0177 & 0.9941 & 0.9685\\
Scale only & 0.3071 & 0.2875 & 0.0166 & 0.7271 & 0.9064\\
Gram at full norm & 0.3876 & 0.3673 & 0.0172 & 0.3718 & 0.9042\\
Rotated at full norm & 0.3623 & 0.3401 & 0.0188 & 0.8648 & 0.9451\\
\midrule
Isotropic trace & 0.2710 & 0.2512 & 0.0166 & 0.8378 & 0.9311\\
Velocity smoothing & 0.3224 & 0.1753 & 0.1430 & 1.0684 & 0.7699\\
Full, $r\ge0.25$ & 0.2822 & 0.2658 & 0.0128 & 1.1977 & 1.0561\\
\bottomrule\end{tabular*}
\end{table}}

\newcommand{\TableRep}{%
\begin{table}[htbp]\centering\small
\caption{\textbf{New training seeds.} Ten paired runs per dimension, with $d=4$. State uses $\lambda=0.187$ at $D=32$ and $0.15$ at $D=64$. Full and Gram-2 use $0.15$ throughout.}\label{tab:Rep}
\begin{tabular*}{\linewidth}{@{\extracolsep{\fill}}lrrrrr@{}}\toprule
$D$ / Objective & $\WN$ & $B_T^2$ & $B_N^2$ & $R_X$ & $R_Z$\\\midrule
32 / Full & 0.4321 & 0.4077 & 0.0213 & 0.5724 & 0.8403\\
32 / State & 0.3357 & 0.3066 & 0.0251 & 0.5737 & 0.8511\\
32 / Gram-2 & 0.3165 & 0.3008 & 0.0128 & 0.5754 & 0.9510\\
\midrule
64 / Full & 1.5748 & 0.6454 & 0.9261 & 0.2982 & 0.7423\\
64 / State & 1.5080 & 0.6438 & 0.8609 & 0.3060 & 0.7584\\
64 / Gram-2 & 1.4229 & 0.6841 & 0.7358 & 0.3085 & 0.8042\\
\bottomrule\end{tabular*}
\end{table}}

\newcommand{\TablePairs}{%
\begin{table}[htbp]\centering\small
\caption{\textbf{Gram-2 minus each alternative.} Entries give paired differences and half-widths of two-sided 95\% Student intervals with nine degrees of freedom. Negative values favor Gram-2. Estimates are unadjusted for multiple comparisons.}\label{tab:Pairs}
\begin{tabular*}{\linewidth}{@{\extracolsep{\fill}}lrrrr@{}}\toprule
$D$ / reference & $\Delta\WN$ & $\Delta B_N^2$ & $\Delta R_X$ & $\Delta R_Z$\\\midrule
32 / state & $-0.0192\pm0.0161$ & $-0.0123\pm0.0007$ & $+0.0016\pm0.0327$ & $+0.0999\pm0.0038$\\
32 / full & $-0.1156\pm0.0166$ & $-0.0086\pm0.0005$ & $+0.0030\pm0.0247$ & $+0.1107\pm0.0039$\\
64 / state & $-0.0851\pm0.0030$ & $-0.1252\pm0.0044$ & $+0.0024\pm0.0022$ & $+0.0458\pm0.0020$\\
64 / full & $-0.1519\pm0.0064$ & $-0.1904\pm0.0070$ & $+0.0102\pm0.0036$ & $+0.0618\pm0.0017$\\
\bottomrule\end{tabular*}
\end{table}}

\newcommand{\TableSliced}{%
\begin{table}[htbp]\centering\small
\caption{\textbf{Projected transport errors, scaled by $10^3$.} The same ten paired seeds per dimension as Table~\ref{tab:Rep}. Random projections use an empirical target (256 directions) or a Gaussian target (1,024 fresh directions). The axis average uses each coordinate once. Excess is the part of the analytic random-projection error beyond its mean and scale terms.}\label{tab:Sliced}
\begin{tabular*}{\linewidth}{@{\extracolsep{\fill}}lrrrr@{}}\toprule
$D$ / objective & Random, empirical & Random, analytic & Axes & Excess\\\midrule
32 / Full & 11.616 & 11.881 & 13.424 & 0.107\\
32 / State & 8.617 & 8.810 & 10.355 & 0.107\\
32 / Gram-2 & 8.773 & 8.950 & 9.793 & 0.105\\
\midrule
64 / Full & 2.647 & 2.933 & 24.513 & 0.103\\
64 / State & 2.725 & 2.991 & 23.472 & 0.101\\
64 / Gram-2 & 3.139 & 3.379 & 22.144 & 0.092\\
\bottomrule\end{tabular*}
\end{table}}

\newcommand{\TableHeld}{%
\begin{table}[htbp]\centering\small
\caption{\textbf{One training seed, six EMA models.} FID and recall use one-step samples and two evaluation seeds. Noise cycles use 2,048 common draws. The last columns give RGB PSNR in dB over all 5,000 validation images. Each budget counts calls in both directions.}\label{tab:Held}
\begin{tabular*}{\linewidth}{@{\extracolsep{\fill}}lrrrrrr@{}}\toprule
Objective & FID & Recall & $R_Z(1)$ & $R_Z(8)$ & $1+1$ & $8+8$\\\midrule
Baseline & 121.55 & 2.23\% & 0.887 & 0.144 & 7.54 & 19.02\\
Reverse path & 123.24 & 2.25\% & 0.907 & 0.098 & 7.52 & 23.76\\
Half full & 123.98 & 2.04\% & 0.668 & 0.081 & 10.96 & 24.90\\
Full & 129.99 & 1.68\% & 0.466 & 0.063 & 12.92 & 25.81\\
Gram-1 & 121.53 & 1.65\% & 0.647 & 0.082 & 13.27 & 25.79\\
Gram-2 & 125.35 & 1.38\% & 0.532 & 0.067 & 15.77 & 26.69\\
\bottomrule\end{tabular*}
\end{table}}

\newcommand{\TableSpectrum}{%
\begin{table}[htbp]\centering\small
\caption{\textbf{Full EMA Jacobians.} A and B use the first and next six Gaussian draws. We average the minimum and tenth percentile of each spectrum separately, with the median minimum also shown for B. The final column averages the reverse norm on six encoded validation images.}\label{tab:Spectrum}
\begin{tabular*}{\linewidth}{@{\extracolsep{\fill}}lrrrrrr@{}}\toprule
Objective & Min A & Min B & Med.\ B & $q_{10}$ A & $q_{10}$ B & $\|DH\|$\\\midrule
Baseline & 0.00043 & 0.00044 & 0.00039 & 0.059 & 0.052 & 2.38\\
Reverse path & 0.00056 & 0.00048 & 0.00052 & 0.058 & 0.051 & 2.75\\
Half full & 0.00116 & 0.00052 & 0.00056 & 0.092 & 0.071 & 3.19\\
Full & 0.03795 & 0.02227 & 0.01032 & 0.170 & 0.148 & 3.60\\
Gram-1 & 0.00095 & 0.00055 & 0.00053 & 0.079 & 0.066 & 3.01\\
Gram-2 & 0.00102 & 0.00063 & 0.00062 & 0.103 & 0.084 & 2.98\\
\bottomrule\end{tabular*}
\end{table}}

\fmtitle{When Does Round-Trip Supervision\\Hurt Few-Step Flow Maps?}
\fmauthor{Hyunmog Kim}
\fmaffil{Independent Researcher}
\fmemail{hyunmog2020@alumni.kaist.ac.kr}

\begin{document}

\makefmheader{%
A flow map can reconstruct images well yet fail to recover the noise used to generate new ones. We study these two cycles in a network trained in both directions. For linear generators and thin Gaussian targets, we derive a sharp trade-off between distribution matching and noise recovery under a global Lipschitz bound on a possibly nonlinear reverse map. We then weight the training residual by the local sensitivity of the forward map. Relative to full supervision, this improves Gaussian moment matching on synthetic data and image reconstruction on CIFAR-10, at a cost in noise recovery. Tuning a simpler displacement penalty nearly closes the image reconstruction gap. Even at similar reconstruction quality, the two penalties differ substantially in generation quality and noise recovery.
}

\begin{figure}[htbp]
\centering
\includegraphics[width=\linewidth]{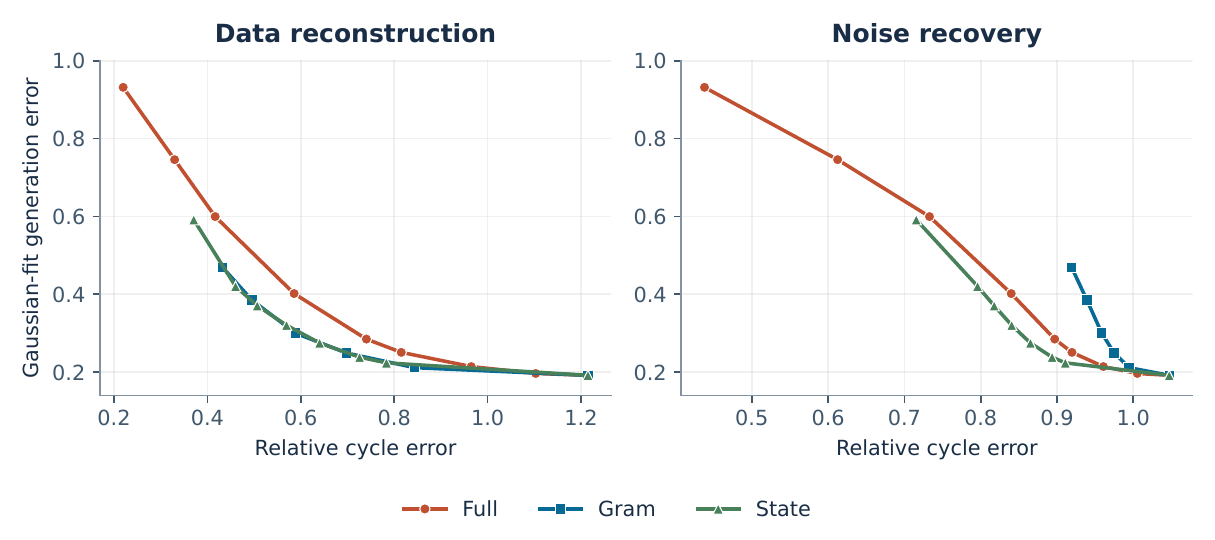}
\caption{\textbf{The preferred penalty depends on the cycle.} Each point averages five training seeds at one loss weight for a thin Gaussian target ($D=32$, $d=4$). The same generators appear in both panels. Lower is better on both axes. Gram and State follow similar curves for data reconstruction, yet Gram recovers less noise at similar generation error. Lines connect sampled weights.}
\label{fig:cycles}
\end{figure}

\section{Introduction}\label{sec:intro}
Inverting an image for editing should preserve its content when the edit is set to zero. Recovering a generative seed requires preserving the original noise. An exact flow can do both. A learned map that jumps across a long time interval may preserve one cycle much better than the other. This distinction matters for methods that compress a flow into a few network calls~\citep{song2023consistency,kim2024ctm,frans2025shortcut,geng2025meanflow,boffi2025flowmap}.

Consider a direction in which the data have very little variation. A generator can match the target by strongly contracting that direction. Reconstructing the noise then requires the reverse map to amplify tiny differences. An image can look nearly unchanged even when that amplification falls short. This example motivates three questions. How much generation accuracy must a model give up to recover its noise under a bound on amplification? Does the same cost apply to data reconstruction? Can training favor the directions most relevant to the data?

We answer the first question exactly for a linear generator and an arbitrarily nonlinear, globally Lipschitz reverse map. A thin Gaussian target isolates the role of small variances on a connected distribution with full support. We derive the entire frontier and exhibit the different scales of the two reconstruction errors on that frontier. A separate covering argument gives a weaker result for nonlinear generators.

We address the other questions empirically. Our loss weights a velocity residual by the Gram matrix of the forward Jacobian. We compare it with changing the penalty strength, reweighting time intervals, rotating the Gram matrix and matching residual-gradient norms. In controlled experiments the generation benefit relative to full supervision survives new training seeds. Its size depends on the alternative and the dimension. Figure~\ref{fig:cycles} shows why reporting only data reconstruction misses a substantial cost. On CIFAR-10 we find the same tension across repeated training runs. The gain in image reconstruction is largest when the network gets just one call in each direction. Changing the reference loss can even change which cycle pays a cost.

\section{Two-Time Maps and the Two Cycles}\label{sec:setup}
\subsection{Signed steps and MeanFlow regression}\label{sec:mf_setup}
Let $x_0\sim p_{\mathrm{data}}$ on $\R^D$ and $\epsilon\sim\mathcal{N}(0,I_D)$ independently. Under the linear stochastic interpolant schedule ($t{=}0$ data, $t{=}1$ Gaussian prior)~\citep{karras2022edm,lipman2023flow,geng2025meanflow}, let $z_t = (1-t)x_0 + t\epsilon$ with path velocity $v = \dot z_t = \epsilon - x_0$. For any start time $s\in[0,1]$ and target time $\tau\in[0,1]$ with signed step $h := s - \tau \in [-1,1]$, a two-time flow map is parameterized through an average velocity network $u_\theta:\R^D\times[0,1]\times[-1,1]\to\R^D$ as follows.
\begin{equation}\label{eq:flowmap}
\Phi_{s\to\tau}(z) \;=\; z - (s-\tau)\,u_\theta(z,\, s,\, s-\tau) \;=\; z - h\,u_\theta(z,\, s,\, h).
\end{equation}
We write $F=\Phi_{1\to t_{\min}}$ for generation and $H=\Phi_{t_{\min}\to 1}$ for inversion, with $t_{\min}=0.002$. Positive steps generate and negative steps invert. For $t>r$, composing the two maps gives a displacement equal to $-(t-r)$ times the difference between their average velocities. Thus exact closure on the input is equivalent to
\begin{equation}\label{eq:antisym}
u_\theta\bigl(\Phi_{t\to r}(z_t),\, r,\, r-t\bigr) \;=\; u_\theta(z_t,\, t,\, t-r).
\end{equation}

\paragraph{MeanFlow regression objective.}
For the ideal average velocity, differentiating its time integral at fixed $r$ gives a total derivative along the flow. MeanFlow~\citep{geng2025meanflow} uses the sampled path velocity $v$ and a stop-gradient target. With $\sg$ denoting stop-gradient, we use
\begin{equation}\label{eq:mf_loss}
u_{\mathrm{tgt}} = \sg\!\Bigl(v - (t-r)\bigl[(\partial_z u_\theta)v + \partial_t u_\theta + \partial_h u_\theta\bigr]\Bigr), \qquad
\mathcal{L}_{\mathrm{MF}}(\theta) = \E\!\left[\frac{\mathcal{E}(u_\theta - u_{\mathrm{tgt}})}{\sg(\mathcal{E}(u_\theta - u_{\mathrm{tgt}}))+c_0}\right],
\end{equation}
where $(\partial_z u_\theta)v + \partial_t u_\theta + \partial_h u_\theta$ is computed in a single forward-mode JVP (\texttt{torch.func.jvp} on $(z,t,r)\mapsto u_\theta(z,t,t-r)$ along tangent $(v,1,0)$). Following standard conventions, $\mathcal{E}(\Delta)$ denotes coordinate-summed squared norm $\|\Delta\|_2^2$ with $c_0{=}1$ and $75\%$ diagonal pairs ($r{=}t$) on image latents, and coordinate-averaged $\|\Delta\|_2^2/D$ with $c_0{=}0.25$ and $50\%$ diagonal pairs on synthetic vectors.

\paragraph{Signed time conditioning.}
We use an odd transform of the gap to distinguish opposite directions while keeping a finite derivative at zero,
\begin{equation}\label{eq:signed_asinh}
c_t = \tfrac{1}{4}\log(t + \delta_0), \qquad
c_h = \tfrac{1}{4}\asinh(h/\tau_0) = \tfrac{1}{4}\operatorname{sign}(h)\log\!\Bigl(\tfrac{|h|}{\tau_0}+\sqrt{1+(h/\tau_0)^2}\Bigr),
\end{equation}
with $\tau_0=10^{-2}$. The synthetic MLP takes these two scalars directly ($\delta_0=10^{-5}$). The image networks embed time and gap separately ($\delta_0=10^{-6}$ in float32).

\paragraph{Evaluation.}
Let $F_n,H_n$ compose $n$ equal time intervals in opposite directions. For noise $Z$ and independent data $X$, define
\begin{equation}\label{eq:cycles}
R_Z(n)=\E\frac{\|H_n(F_n(Z))-Z\|_2}{\|Z\|_2},\qquad
R_X(n)=\E\frac{\|F_n(H_n(X))-X\|_2}{\|X\|_2}.
\end{equation}
We omit $n$ for one step each way. RGB reconstruction also includes an encoder and decoder. Section~\ref{sec:theory} uses an unnormalized squared noise error $C$. Neither relative error in~\eqref{eq:cycles} equals $C$.

\subsection{Auxiliary losses and controls}\label{sec:penalties}

Let $\mathbf{1}_{\mathcal{O}} = \mathbf{1}\{t-r > 10^{-4}\}$ indicate off-diagonal pairs in a minibatch, let $z_r = \sg(z_t - (t-r)u_\theta(z_t,t,t-r))$ be the detached forward bridge point, and let $e_\theta(z_t,t,r) := u_\theta(z_t,t,t-r) - u_\theta(z_r,r,r-t)$ be the velocity round-trip residual. With adaptive weight $w_{\mathrm{inv}}(q)=(\sg(q)+c_0)^{-1}$ and total objective $\mathcal{L}(\theta)=\mathcal{L}_{\mathrm{MF}}(\theta)+\lambda(k)\,\mathcal{L}_{\mathrm{aux}}(\theta)$ (masked to zero on diagonal $r{=}t$ samples and linearly ramped after a brief warm-up), we compare three objectives.
\begin{align}
\mathcal{L}_{\mathrm{rev}}(\theta) &= \E\!\bigl[\mathbf{1}_{\mathcal{O}}\,w_{\mathrm{inv}}\bigl(\mathcal{E}(e_\theta)\bigr)\,\mathcal{E}(e_\theta)\bigr] && \text{(\textbf{full}, velocity round-trip),}\label{eq:l_rev}\\
\mathcal{L}_{\mathrm{state}}(\theta) &= \E\!\bigl[\mathbf{1}_{\mathcal{O}}\,w_{\mathrm{inv}}\bigl((t-r)^2\mathcal{E}(e_\theta)\bigr)\,(t-r)^2\mathcal{E}(e_\theta)\bigr] && \text{(\textbf{state}, state-space residual),}\label{eq:l_state}\\
\mathcal{L}_{\mathrm{jac}}(\theta) &= \E_{\xi\sim\mathcal{N}(0,I)}\!\bigl[\mathbf{1}_{\mathcal{O}}\,w_{\mathrm{inv}}\bigl(\mathcal{E}((\partial_z u_\theta)\xi)\bigr)\,\mathcal{E}\bigl((\partial_z u_\theta)\xi\bigr)\bigr] && \text{(\textbf{jacfrob}, smoothing control).}\label{eq:l_jac}
\end{align}
Full penalizes velocity disagreement. State penalizes displacement, so shorter intervals receive less weight before adaptive normalization. Velocity smoothing regularizes the derivative of the velocity field with a Gaussian probe. It gives no direct supervision at negative steps.

\paragraph{Direct reverse-path control.}
We also train a reverse MeanFlow target on $z_r^{\rm path}=(1-r)x_0+r\epsilon$ at signed gap $r-t$, using the same off-diagonal examples. This control exposes the network to negative steps independently of errors in its own forward endpoint. The two objectives use the same number of eligible examples but differ in derivative cost.

\subsection{Relation to invertible generative models}\label{sec:nf}
Classical normalizing flows impose a bijection and use change of variables~\citep{dinh2017realnvp,behrmann2019iresnet}. Normalizing Flow Maps~\citep{ruscio2026nfm} build invertibility into the map architecture. Our network can violate closure even after training. This allows us to measure what changes when the penalty is relaxed. Injective and surjective models also change the role of ambient coordinates~\citep{brehmer2020mflow,nielsen2020survae,caterini2021rectangular}. The cost of poorly conditioned inverses and the geometry of thin supports have been studied in both flow models and manifold learning~\citep{behrmann2021understanding,cornish2020relaxing,loaizaganem2022overfitting,loaizaganem2024manifold,verine2023bilipschitz}.

Bidirectional and inversion models couple paths in several ways~\citep{li2024bcm,starodubcev2024icd,igct2025}. BiFM~\citep[Sec.~4.2]{bifm2026} includes a consistency term between paired average velocities. Our full loss evaluates the reverse query at the network's predicted endpoint. The direct reverse-path control above is our own ablation. The Jacobian weighting in Section~\ref{sec:remedies} changes training and adds no guidance calls at inference, a different use of local derivatives from inference-time guidance~\citep{huang2026fmrg}.

\section{Generation and Noise Recovery on Thin Targets}\label{sec:theory}

Fix an orthogonal decomposition $\R^D = T \oplus N$ into a $d$-dimensional tangent subspace $T$ and an $m$-dimensional normal subspace $N$ ($m := \codim \ge 1$), with orthogonal projections $P_T, P_N$. Let $\mu_\varepsilon := \mathcal{N}(0, I_T \oplus \varepsilon^2 I_N)$ ($0<\varepsilon<1$) represent an $\varepsilon$-thin Gaussian target. Proofs of all results appear in Appendix~\ref{app:proofs}.

\subsection{Contraction and inverse sensitivity}

\begin{proposition}[Exact recovery and inverse sensitivity]\label{prop:escape}
Let $Z=(Z_T,Z_N)\sim\mathcal{N}(0,I_D)$ and $p_\theta = F_\#\mathcal{N}(0,I_D)$. Over unconstrained measurable maps $(F,H)$, $\Wtwo(p_\theta,\mu_\varepsilon) + \lambda\E[\|H(F(Z))-Z\|_2^2]$ attains \emph{zero} for all $\lambda\ge 0$ and $\varepsilon>0$ via $F(z_T,z_N)=(z_T,\varepsilon z_N)$ and $H(x_T,x_N)=(x_T,\varepsilon^{-1}x_N)$. Conversely, suppose $H(F(z))=z$ for all $z\in\R^D$.
\begin{enumerate}
\item[(a)] If $F,H\in C^1(\R^D,\R^D)$ and $F$ has affine normal action $F(z_T,z_N)=(a(z_T,z_N),\,c_0+B(z_T)z_N)$ with $P_N\Sigma_\theta P_N\preceq\kappa^2 I_N$ ($\kappa>0$), then $\sup_{x\in\R^D}\|DH(x)\|_{\mathrm{op}}\ge 1/\kappa$.
\item[(b)] For arbitrary measurable $F$ and globally $L$-Lipschitz $H$ without coordinate-splitting assumptions, if $P_N\Sigma_\theta P_N\preceq\varepsilon^2 I_N$ and $\E[\|P_T F(Z)\|_2^2]\le M^2$ for a fixed $M>0$, then $L = \Omega(\varepsilon^{-(\codim)/D})\to\infty$ as $\varepsilon\to 0$.
\end{enumerate}
\end{proposition}

The proposition separates algebraic invertibility from the cost of amplification. Once the generated covariance has a floor in normal directions, Gelbrich's bound~\citep{gelbrich1990formula} yields a distribution-free consequence.

\begin{theorem}[Normal-floor Wasserstein lower bound]\label{thm:obs}
Let $p_\theta$ and $p_{\mathrm{data}}$ have finite second moments on $\R^D$. If $P_N\Sigma_\theta P_N \succeq \kappa^2 I_N$ and $P_N\Sigma_{\mathrm{data}}P_N \preceq \varepsilon^2 I_N$ with $\kappa\ge\varepsilon$, then without assuming Gaussianity of either measure,
\begin{equation}\label{eq:w2_floor}
\Wtwo(p_\theta,\, p_{\mathrm{data}}) \;\ge\; (\codim)(\kappa - \varepsilon)^2.
\end{equation}
Equality holds whenever $p_\theta = \nu_T \otimes \mathcal{N}(0,\kappa^2 I_N)$ and $p_{\mathrm{data}} = \nu_T \otimes \mathcal{N}(0,\varepsilon^2 I_N)$ share a common finite-second-moment tangent marginal $\nu_T$ on $T$ with independent centered isotropic Gaussian normal marginals.
\end{theorem}

\subsection{Exact frontier for linear generators and nonlinear inverters}

For linear generators we can dispense with the assumed covariance floor and bound noise recovery directly.

\begin{theorem}[Exact generation--inversion Pareto frontier]\label{thm:pareto}
Let $F:\R^D\to\R^D$ be any linear map, $Z\sim\mathcal{N}(0,I_D)$, $\mu_\varepsilon = \mathcal{N}(0, I_T \oplus \varepsilon^2 I_N)$ with $0<\varepsilon<1$ and $m = \codim \ge 1$, and let $H:\R^D\to\R^D$ be \emph{any} (possibly nonlinear) globally $L$-Lipschitz map with $1 \le L < 1/\varepsilon$. Define generation error $G := \Wtwo(F_\#\mathcal{N}(0,I_D),\,\mu_\varepsilon)$ and round-trip error $C := \E_Z\bigl[\|H(F(Z)) - Z\|_2^2\bigr]$. Then
\begin{equation}\label{eq:pareto}
\sqrt{C} + L\sqrt{G} \;\ge\; \sqrt{\codim}\,(1 - L\varepsilon).
\end{equation}
Moreover,~\eqref{eq:pareto} is \emph{tight along the entire frontier}. For every $\kappa\in[\varepsilon, 1/L]$, the linear pair $F_\kappa = I_T \oplus \kappa I_N$ and $H_L = I_T \oplus L I_N$ achieves $G = (\codim)(\kappa-\varepsilon)^2$ and $C = (\codim)(1-L\kappa)^2$, attaining exact equality in~\eqref{eq:pareto}.
\end{theorem}

\paragraph{What the frontier says about data.}
At one endpoint $F_\varepsilon$ matches the target exactly and $C=m(1-L\varepsilon)^2$. At the other, $\kappa=1/L$ allows exact noise recovery at positive generation cost. If $L\ge 1/\varepsilon$, the displayed lower bound becomes nonpositive and the exact inverse in Proposition~\ref{prop:escape} is feasible.

For $X\sim\mu_\varepsilon$ the attaining pair has data error
\begin{equation}\label{eq:dataexample}
\E\|F_\kappa(H_L(X))-X\|_2^2
=(1-L\kappa)^2\E\|P_N X\|_2^2=\varepsilon^2 C .
\end{equation}
Both compositions multiply normal coordinates by $L\kappa$. The inputs to the two compositions have different normal variances. At $\kappa=\varepsilon$ with fixed $L$, the data error therefore tends to zero as $\varepsilon\to0$ while $C$ tends to $m$. This identity describes the attaining family. It supplies no general bound on the data error of a learned map.

\begin{corollary}[Optimal scales under a weighted penalty]\label{cor:attr}
Under the hypotheses of Theorem~\ref{thm:pareto} ($1\le L < 1/\varepsilon$), for every $\lambda>0$, the global minimum of $\mathcal{J}_\lambda(F,H) = \Wtwo(F_\#\mathcal{N}(0,I_D),\mu_\varepsilon) + \lambda\E[\|H(F(Z))-Z\|_2^2]$ over all linear $F$ and all (possibly nonlinear) $L$-Lipschitz $H$ has optimal value achieved by linear $(F^\star, B^\star) = ((I_T \oplus \kappa^\star I_N)Q,\, Q^\top(I_T \oplus L I_N))$ for any orthogonal $Q\in O(D)$, with uniquely determined singular values $\{1^d,\,(\kappa^\star)^{\codim}\}$, saturated normal inverse norm $\|B^\star P_N\|_{\mathrm{op}}=L$, and
\begin{equation}\label{eq:kappa_star}
\kappa^\star(\lambda,L) \;=\; \frac{\varepsilon + \lambda L}{1 + \lambda L^2} \;\in\; \Bigl(\varepsilon,\, \tfrac{1}{L}\Bigr),
\qquad
G^\star = (\codim)(\kappa^\star-\varepsilon)^2,
\qquad
C^\star = (\codim)(1-L\kappa^\star)^2.
\end{equation}
The optimal normal scale increases strictly with $\lambda$ from $\varepsilon$ towards $1/L$. The optimum only requires a larger normal scale when the reference scale lies below $\kappa^\star$.
\end{corollary}

\subsection{Where the inverse constraint becomes active}
A noisy endpoint has more room to retain information over much of the interpolation. The following result locates the transition for a map from the prior to a single endpoint. A multistep inverse with the same global bound on its composition remains subject to the same constraint.

\begin{proposition}[Boundary localization along Gaussian interpolants]\label{prop:boundary}
For $x_0\sim\mu_\varepsilon$ ($0<\varepsilon<1$) and independent $\epsilon\sim\mathcal{N}(0,I_D)$, $z_r=(1-r)x_0+r\epsilon$ has tangent variance $\sigma_\parallel^2(r)=(1-r)^2+r^2\in[\tfrac{1}{2},1]$ and normal variance $\sigma_\perp^2(r)=(1-r)^2\varepsilon^2+r^2$, which attains its minimum $\frac{\varepsilon^2}{1+\varepsilon^2}<\varepsilon^2$ at $r_0=\frac{\varepsilon^2}{1+\varepsilon^2}$ and increases strictly on $[r_0,1]$ to $1$. Under backward capacity $L$ satisfying $\sqrt{2}\le L < 1/\varepsilon$, the equation $\sigma_\perp(r)=1/L$ has a unique root $r_{\mathrm{crit}}(L)\in(r_0,1)$, with $r_{\mathrm{crit}}(L) = \tfrac{1}{L} + \mathcal{O}(\varepsilon^2)$. For a linear generator from the prior, a globally $L$-Lipschitz inverter, $\lambda>0$ and $r<r_{\rm crit}$ the optimal normal scale is $\kappa^\star_r=(\sigma_\perp(r)+\lambda L)/(1+\lambda L^2)$. The resulting generation error $m(\kappa_r^\star-\sigma_\perp(r))^2$ grows as $r$ decreases from $r_{\rm crit}$ to $r_0$. For $r\ge r_{\rm crit}$ both errors can vanish.
\end{proposition}

\subsection{A covering bound for nonlinear generators}
The next argument requires a covering assumption on a tube around $\mathcal M$. Write $G$ for the generator in this result only.

\begin{theorem}[Nonlinear co-Lipschitz tube-mass bound]\label{thm:r2d}
Assume $L>0$, $\codim\ge 1$ and $\delta\in(0,1/8)$. Let $G:\R^D\to\R^D$ be $\Lambda$-Lipschitz, let $R_\delta$ satisfy $\Pr(\|Z\|_2>R_\delta)\le\delta$ for $Z\sim\mathcal{N}(0,I_D)$, and set $M_\delta := \Lambda R_\delta + \|G(0)\|_2>0$. Suppose $\mathcal{M}\subset\R^D$ admits covers of $\{x\in B(0,M_\delta):\dist(x,\mathcal{M})\le w\}$ by at most $C_{\mathcal{M}}(M_\delta/w)^d$ Euclidean balls of radius $w$ for all $w\in(0,M_\delta]$, and suppose on an event $B$ with $\Pr(Z\in B)\ge 1-\delta$ an $L$-Lipschitz map $H$ satisfies $\|H(G(z))-z\|_2\le\rho$. Then for every positive $w\in[\rho/L,\,M_\delta]$,
\begin{equation}\label{eq:tube}
\Pr\bigl[\dist(G(Z),\mathcal{M})\le w\bigr] \;\le\; 2\delta + K\,w^{\codim},
\qquad
K := \omega_D(2\pi)^{-D/2}C_{\mathcal{M}} M_\delta^d\,(2L)^D.
\end{equation}
Consequently, if $w^\star := \bigl((\tfrac{1}{4}-2\delta)/K\bigr)^{1/(\codim)} \ge \rho/L$ (and $w^\star\le M_\delta$), then any target $p_{\mathrm{data}}$ satisfying $\Pr_{X\sim p_{\mathrm{data}}}[\dist(X,\mathcal{M})>\varepsilon]\le 2\delta$ with $\varepsilon < w^\star$ obeys $\Wtwo(G_\#\mathcal{N}(0,I_D),\,p_{\mathrm{data}})\ge (\tfrac{3}{4}-2\delta)(w^\star-\varepsilon)^2$.
\end{theorem}
Here $\omega_D$ is the volume of the Euclidean unit ball. Markov's inequality gives the event in the theorem with $\rho=\sqrt{C/\delta}$ for positive $C$, and exact closure almost surely covers $C=0$. The scale condition on $w^\star$ can fail. The covering result gives no sharp nonlinear frontier.

\paragraph{Scope.}
The global bound on the reverse map is an assumption of the theory. Local Jacobian norms at sampled inputs describe sensitivity at those inputs. They cannot certify the global bound. The neural objective also samples time intervals and shares parameters between directions. Its penalty coefficient cannot be identified with the weight in Corollary~\ref{cor:attr}.

\section{Weighting the Residual by Forward Sensitivity}\label{sec:remedies}
A small perturbation $v$ of the starting state changes the predicted endpoint by $Jv$ to first order, where $J=D_z\Phi_{t\to r}(z_t)$. We use this linearization to assign less weight to residuals in directions the map already contracts. Write $M=J^\top J$, $b=1/D$ for synthetic vectors and $b=1$ for images. For $e=e_\theta$ from Section~\ref{sec:penalties}, set
\begin{equation}\label{eq:l_soft}
q=b\,e^\top\sg(M\sg(e)),\qquad
\mathcal L_{\mathrm{Gram},\alpha}
=\E\left[\mathbf 1_{\mathcal O}\,\frac{\alpha q}{\sg(q)+c_0}\right].
\end{equation}
One Jacobian-vector product followed by a vector-Jacobian product computes $Me$. We detach that vector, the bridge and the denominator. This avoids differentiating through the Jacobian. The implementation clips tiny negative inner products from roundoff to zero. Along a right singular vector the Gram matrix acts by the squared singular value. It can amplify expansive directions and need not be a projection onto the data tangent space.

\paragraph{Scale and direction.}
For one active example, before the outer loss weight, the residual gradients are
\begin{equation}\label{eq:grad_compare}
g_{\mathrm{full}}=\frac{2b e}{b\|e\|_2^2+c_0},\qquad
g_{\mathrm{Gram},\alpha}=\frac{\alpha b Me}{b e^\top Me+c_0}.
\end{equation}
We call $\alpha=1$ Gram-1 and $\alpha=2$ Gram-2. For $M=I$, Gram-1 is equivalent in gradient to Full at half weight. For general $M$, Gram-2 at weight $\lambda$ is exactly Gram-1 at $2\lambda$. It restores the coefficient of two but leaves the norm ratio dependent on the residual and the Jacobian. For $M=\beta I$, $\beta>0$, the Gram-1 ratio approaches one half when both $b\|e\|^2$ and $b\beta\|e\|^2$ dominate $c_0$.

\paragraph{Controls.}
For the same current model and example let $a=\|g_{\mathrm{Gram},2}\|/\|g_{\mathrm{full}}\|$. Our scale-only control uses $a g_{\mathrm{full}}$ and our norm-matched control uses $g_{\mathrm{Gram},2}/a$. We guard divisions at $10^{-20}$ and implement a prescribed direction $g$ through $e^\top\sg(g)$. A rotated control uses $Q^\top M Q$, with one fixed Haar orthogonal matrix per seed obtained by Gaussian QR with diagonal sign correction. This preserves the spectrum at a given input while changing the directions. Matching residual gradients does not equate the resulting parameter gradients or Adam updates.

\section{Experiments}\label{sec:exp}
\subsection{Checking the sharp bound}\label{sec:exp_matrix}
For a Gaussian target with standard deviation matrix $S$, we minimize
\[
\min_{F,B,Q}\ \|F-SQ\|_F^2+\lambda\|BF-I\|_F^2,\qquad Q^\top Q=I,\quad \|B\|_{\mathrm{op}}\le L.
\]
Minimizing over $Q$ yields the exact Gaussian $\Wtwo$. We alternate orthogonal Procrustes alignment, a capped inverse from the SVD and a linear solve for $F$. We independently evaluate the resulting Gaussian transport cost. This numerical exercise checks attainment by linear maps. The proof covers nonlinear inverters as well.

The weight, dimension and endpoint sweeps contain 8, 5 and 10 rows respectively, each with three dense starts. The weight sweep includes zero. The 22 positive-weight rows contain 20 distinct settings after removing overlapping conditions. For the positive-weight rows the maximum absolute differences between individual runs and the analytic values were below $10^{-12}$ for both $G$ and the smallest singular value of the normal output block (of the full matrix when $D=d$). A separate unconstrained comparison recovers normal amplification $20$ at $\varepsilon=0.05$. A cap of four is attained on the normal subspace only when that subspace exists and the constraint binds (Appendix~\ref{app:validation}).

\subsection{When does Full increase Gaussian-fit error?}\label{sec:exp_neural}
We train a four-layer SiLU MLP with hidden width 160 on the target in Section~\ref{sec:theory} at $\varepsilon=0.05$. We evaluate the exponential moving average (EMA) on 4,096 independent Gaussian inputs and 4,096 independent data samples. To isolate changes in second moments, $\WN$ denotes the squared Wasserstein distance from the Gaussian fitted to generated samples to the analytic target. Higher moments are invisible to this metric. We report the identity
\[
\WN=\|\widehat\mu\|^2+B_T^2+B_N^2+B_{\rm cross},
\]
where $B_T^2$ and $B_N^2$ are squared Bures distances of the marginal covariance blocks. The remainder $B_{\rm cross}$ is the joint covariance distance squared minus those two terms.

\TableNeuralCodim

\paragraph{Ambient dimension.}
With $d=4$, Full improves the data cycle at every tested dimension. At $D=8$ it also reduces generation error. At $D=32$ the increase of about $0.210$ is almost entirely in the tangent covariance block. At $D=64$ the normal block rises by $0.2395$ and the tangent block improves slightly (Table~\ref{tab:neural_codim}). The latter pattern is consistent with a cost of retaining normal variation. The former cannot be explained by a normal covariance floor alone.

\TableIntrinsic

\paragraph{Fixed parameter count.}
Changing $D$ changes the first and last layers. Table~\ref{tab:Intrinsic} instead holds $D$ fixed while varying the number of unit-variance coordinates. The cost peaks at an intermediate $d$ and changes sign at $d=24$. At $d=32$ Full beats Gram-2 on both generation and data reconstruction. Codimension alone therefore fails to predict the outcome in these networks.

\subsection{What does Gram weighting change?}
\TableControls

At $D=32$, $d=4$, we set $\lambda=0.15$ except for the baseline and half-weight control. With the identity metric the detached objective reproduced the generation and cycle metrics of half-weight Full on every seed. Gram-2 likewise reproduced Gram-1 with doubled weight. In the last 200 updates of Gram-2 training, the batch-averaged ratio $a$ in Section~\ref{sec:remedies} averaged $0.529$ over five seeds. The ratio of per-coordinate RMS residual gradients on normal versus tangent coordinates averaged $0.113$ for Gram-2 and $0.693$ for Full. Both statistics concern gradients with respect to the residual.

The scale-only control reduces Gaussian-fit error from $0.402$ to $0.307$, close to Gram-2 at $0.301$ (Table~\ref{tab:Controls}). Restoring the Full norm brings the Gram error back to $0.388$, close to Full at $0.402$, while improving the data cycle. Rotating the norm-matched metric changes $R_X$ from $0.372$ to $0.865$ despite a slightly lower generation error. Direction matters most clearly for data reconstruction. Clipping the time interval can also keep $B_N^2$ small, but gives little improvement over baseline in $R_X$.

\paragraph{A simpler alternative.}
State weights each velocity disagreement by the squared interval length before normalization. We swept its weight on seeds 0--4. To approximate the mean $R_X$ of Gram-1 and Gram-2 we selected $0.117$ and $0.187$, respectively. On seeds 5--9, Gram-2 minus State at $0.187$ gave a generation difference of $-0.0297$ with a paired 95\% interval $[-0.0657,0.0062]$. For Gram-1 minus State at $0.117$ the corresponding difference was $-0.0144$ with interval $[-0.0340,0.0052]$. Neither comparison resolved a clear generation advantage on those five seeds.

\TableRep
\TablePairs

\paragraph{New paired runs.}
We retained the stronger Gram setting and the selected State weight at $D=32$ for ten additional training seeds (10--19). At $D=64$ we compared all three penalties at the same weight on seeds 5--14, following an initial comparison on 0--4. Tables~\ref{tab:Rep} and~\ref{tab:Pairs} report only the new sets. At each dimension Gram-2 reduced generation error and increased noise error in all ten pairs against Full.

At $D=32$, the new paired difference in Gaussian-fit error against State was $-0.0192$ with interval $[-0.0354,-0.0031]$. The data error difference was small and uncertain. These results support a modest improvement at the selected weight, with a sizable noise cost. At $D=64$, the reduction in normal covariance error more than accounts for the generation benefit. Tangent covariance and both reconstruction errors worsen relative to Full. This separates the observed high-dimensional trade-off from the behavior at $D=32$.

\subsection{Does the ranking survive a change of metric?}
For each of two checks, we repeated the same 60 training runs and verified that the moment and cycle scores agreed to within $10^{-7}$ before calculating additional metrics. For each unit direction $u$ we compute the one-dimensional squared Wasserstein distance between the projected generator sample and the projected target. Averaging over uniform directions estimates the squared sliced Wasserstein distance. It can detect departures from Gaussianity while assigning different importance to covariance errors.

\TableSliced

First we sort two sets of 4,096 projected samples and average squared paired differences. Then we use fresh directions and integrate against the exact target quantile (Appendix~\ref{app:validation}). The second check removes sampling variation on the target side. Both tests use common directions across methods within a dimension.

Both tests favor Gram-2 over Full in all ten pairs at $D=32$ and favor Full in all ten pairs at $D=64$ (Table~\ref{tab:Sliced}). In the analytic test the paired changes, multiplied by $10^3$, are $-2.931\pm0.486$ and $+0.445\pm0.024$ respectively (95\% intervals conditional on the directions). At $D=32$ the difference against State is unresolved ($+0.139\pm0.478$). Averaging over the original coordinate axes favors Gram-2 over Full at both dimensions.

At $D=64$ the analytic projected distance increases even though the part beyond projected means and standard deviations decreases by $0.011$ in the same units. The increase therefore comes from the projected mean and scale terms. The reversal illustrates how a change of metric can matter even for errors captured by moments.

\paragraph{Why rankings can change.}
A projection combines tangent and normal variances before measuring the scale discrepancy. For example, take centered diagonal Gaussians with target standard deviations $(1,0.1)$ and candidates $A=(1,0.2)$ and $B=(0.98,0.2)$. Their joint squared transport costs are $0.0100$ and $0.0104$. Along $(1,1)/\sqrt{2}$ the target variance is $0.505$, while $A$ gives $0.520$ and $B$ gives $0.5002$. The projection favors $B$ because its two variance errors partially cancel. This example demonstrates a possible mechanism. The empirical ranking alone does not identify its cause.

\subsection{Which cycle improves on CIFAR-10?}\label{sec:exp_cifar}
The synthetic experiments raise a practical question. If we relax supervision in directions where the generator contracts, can a model reconstruct images better even as it recovers less of its input noise? We test this on a common latent representation, keeping the encoder and decoder fixed across objectives.

\paragraph{Data and checkpoints.}
We fit the autoencoder and flows on the first 45,000 images in the ordered CIFAR-10 training archive. The remaining 5,000 images served as internal validation, including during autoencoder training. We checked the official test batch against its archive checksum and found no exact RGB duplicates between its 10,000 images and the 50,000-image archive. This check permits visually similar pairs. All runs use the final exponential moving average (EMA) after 2,000 updates. We use a fixed checkpoint rule. The additional State sweep uses internal validation to select its weight.

\paragraph{Comparisons.}
We train a SongUNet on CPU for each of seven objectives using the same three training seeds. The primary comparisons pair Gram-2 with Full and State within seed. The nominal weight is $0.05$ except for baseline (zero) and half-weight Full ($0.025$). Gram-2 doubles the coefficient of Gram-1. Equal update counts leave different derivative costs and equal nominal weights can produce different gradient magnitudes. We report individual pairs because three training seeds give little information about the tails of the performance distribution.

\paragraph{Readouts.}
For each original test image $x$, we encode and standardize it, apply $H_n$ then $F_n$, undo standardization and decode. We compute $10\log_{10}(4/\mathrm{MSE})$ in dB, pooling squared errors over all pixels, channels and images on the $[-1,1]$ scale. The autoencoder alone gives $30.31$~dB. The noise cycle uses the opposite order in latent space. One-step generation uses two sets of 5,000 draws per network. We average their Fréchet inception distances (FID)~\citep{heusel2017fid} against the supplied CIFAR moments and their recalls~\citep{kynkaanniemi2019precision} against the first 5,000 training images with $k=5$. The official test images enter only the reconstruction measurement.

% Generated by analysis/roundtrip_cpu/summarize_cpu.py
\begin{table}[htbp]\centering\small
\caption{\textbf{CPU replication across training seeds.} Each row reports the mean and sample standard deviation over three independently trained flow models using the same encoder. Test PSNR uses all 10,000 official images. FID and recall average two sets of 5,000 draws within each seed. Recall is in percent.}\label{tab:cpu_main}
\begin{tabular*}{\linewidth}{@{\extracolsep{\fill}}lrrrr@{}}\toprule
Objective & Test $1+1$ & Test $8+8$ & FID & Recall (\%)\\\midrule
Baseline & $7.37\pm0.91$ & $19.90\pm0.10$ & $121.76\pm1.47$ & $2.39\pm0.44$\\
Reverse path & $7.91\pm1.18$ & $23.78\pm1.25$ & $123.33\pm1.58$ & $2.42\pm0.30$\\
Half full & $10.34\pm0.85$ & $25.25\pm0.41$ & $121.88\pm2.11$ & $2.67\pm0.38$\\
Full & $11.91\pm1.22$ & $26.34\pm0.44$ & $127.50\pm2.56$ & $1.95\pm0.56$\\
State & $9.47\pm0.61$ & $25.23\pm0.44$ & $124.74\pm2.83$ & $2.31\pm0.57$\\
Gram-1 & $12.18\pm1.72$ & $26.02\pm0.47$ & $119.03\pm1.18$ & $2.54\pm0.78$\\
Gram-2 & $14.52\pm1.85$ & $26.99\pm0.64$ & $122.25\pm1.56$ & $1.67\pm0.31$\\
\bottomrule\end{tabular*}\end{table}
\begin{table}[htbp]\centering\small
\caption{\textbf{Paired contrasts by training seed.} Each entry is Gram-2 minus the indicated alternative. The two RGB PSNR columns use the official test set. Recall changes are percentage points. $R_Z$ is relative noise error.}\label{tab:cpu_pairs}
\begin{tabular*}{\linewidth}{@{\extracolsep{\fill}}llrrrrrr@{}}\toprule
Reference & Seed & $1+1$ & $8+8$ & FID & Recall & $R_Z(1)$ & $R_Z(8)$\\\midrule
Full & 1 & $+3.17$ & $+1.20$ & $-5.56$ & $-0.93$ & $+0.068$ & $+0.002$\\
Full & 2 & $+2.89$ & $+0.43$ & $-6.65$ & $-0.24$ & $+0.064$ & $+0.006$\\
Full & 3 & $+1.76$ & $+0.32$ & $-3.52$ & $+0.32$ & $+0.078$ & $+0.004$\\
\midrule
State & 1 & $+5.41$ & $+1.96$ & $-3.71$ & $-1.11$ & $-0.043$ & $-0.031$\\
State & 2 & $+6.07$ & $+1.77$ & $-2.73$ & $-1.13$ & $-0.061$ & $-0.028$\\
State & 3 & $+3.67$ & $+1.54$ & $-1.01$ & $+0.31$ & $-0.079$ & $-0.024$\\
\bottomrule\end{tabular*}\end{table}

\paragraph{Image and noise recovery separate.}
Gram-2 improves test PSNR over Full on every CPU seed at both budgets (Tables~\ref{tab:cpu_main} and~\ref{tab:cpu_pairs}). At one call each way the mean gain is $2.61$~dB. The fraction of test images with lower squared error ranges from $90.8\%$ to $95.5\%$ across the three pairs. With eight calls each way, the gain shrinks to $0.65$~dB and the fraction ranges from $68.7\%$ to $85.3\%$. Noise recovery moves in the opposite direction on every seed, with mean increases in $R_Z$ of $0.070$ and $0.004$, respectively.

\paragraph{The reference matters.}
Against State at the same nominal weight, Gram-2 improves \emph{both} cycles on all three seeds. Mean PSNR rises by $5.05$ and $1.76$~dB, while $R_Z$ falls by $0.061$ and $0.028$. The two methods operate far apart in reconstruction quality. We therefore also adjust the State weight using internal validation and evaluate that choice on two other seeds (Appendix~\ref{app:calibration}).

\paragraph{Generation.}
Gram-2 lowers mean FID by $5.24$ relative to Full and $2.48$ relative to State, with decreases on every seed. Recall falls on two seeds and rises on one against each reference. Gram-1 gives the lowest mean FID ($119.03$) among the seven CPU objectives, while half-weight Full gives the highest mean recall ($2.67\%$). Gram-2 has the highest mean PSNR at both budgets, yet its recall is the lowest. These rankings caution against choosing a penalty from reconstruction alone.

\paragraph{Local conditioning.}
We materialize the full $512\times512$ one-step forward Jacobian at twelve common noise inputs per CPU model. Full gives a higher mean minimum singular value than Gram-2 ($0.0190$ versus $0.0006$) and a higher mean tenth percentile ($0.1542$ versus $0.1001$). The stronger noise recovery of Full thus accompanies less contraction in the lower part of the spectrum (Table~\ref{tab:cpu_aux}). These probes cannot identify the tangent directions of the image distribution.

\begin{figure}[htbp]
\centering
\includegraphics[width=\linewidth]{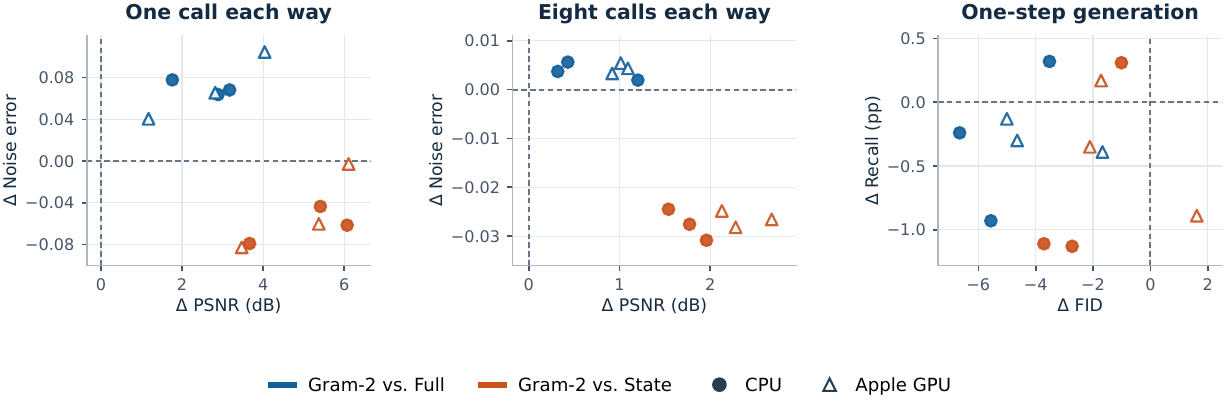}
\caption{\textbf{The choice of reference changes the apparent trade-off.} Each point subtracts a reference model from Gram-2 at the same training seed and on the same device. In the first two panels, rightward shifts improve test reconstruction and downward shifts improve noise recovery. In the last panel, lower FID is to the left and higher recall is up. Recall differences are in percentage points.}
\label{fig:image_pairs}
\end{figure}

\paragraph{Sensitivity to the training device.}
We repeated the three primary objectives with Apple's Metal Performance Shaders (MPS) backend, keeping the results separate (Table~\ref{tab:repeat}). Relative to Full, Gram-2 gains $2.68$ and $1.01$~dB on average, increases noise error at both budgets and reduces mean FID by $3.77$. All three pairs agree in sign on these measures. Relative to State at $0.05$, Gram-2 improves both cycles in every pair, but the FID change ranges from $-2.11$ to $+1.62$. Figure~\ref{fig:image_pairs} shows the variation behind the averages.

\paragraph{How much does tuning State change the comparison?}
Raising the State weight to $0.20$ by a validation rule nearly eliminates the one-step PSNR gap on the other two MPS seeds. Gram-2 minus State is $+0.08$ and $-0.28$~dB. Gram-2 now incurs \emph{higher} one-step noise error on both seeds, while its FID is lower by $29.89$ and $22.61$ (Table~\ref{tab:calibration}). Thus even similar image reconstruction can conceal a large difference in noise recovery and generation. The corresponding increases in $R_Z(1)$ are $0.398$ and $0.300$. The two pairs are exploratory.

\subsection{Sensitivity to architecture and training protocol}
In an earlier sweep using autoencoders trained on all 50,000 images, the change in FID from Full at weight $0.05$ ranges from $-14.39$ at latent dimension 128 to $+3.95$ at 512 for SongUNet (Table~\ref{tab:cifar_main}). For the transformer~\citep{peebles2023dit} at 512, the change is $+28.88$ in the short augmented run and $-46.89$ in the longer unaugmented run. Training duration and augmentation change together. These comparisons cannot isolate either factor. We report the corresponding non-EMA spectral audit separately in Appendix~\ref{app:validation}.

\section{Limitations and conclusion}\label{sec:conclusion}
The sharp result concerns linear generators, a Gaussian target and a global constraint on the reverse map. The moment metric can miss errors in distribution shape. The image comparison uses one autoencoder and a small generator, with three flow seeds per device and only two transfer seeds for the adjusted State weight. The weight grid targets one reconstruction budget. Other choices could change the ranking. The low recall and high FID limit extrapolation to stronger image generators. We have no evidence that the observed local singular values provide a global Lipschitz bound or that the linear frontier is tight for the learned networks.

The practical choice depends on the desired cycle. Full recovered more of the original noise in the paired synthetic runs. Gram weighting reduced normal covariance error at high ambient dimension and improved RGB reconstruction relative to Full in the repeated image study. Its ranking on random projections depended on dimension. In the exploratory image comparison, adjusting the State weight brought test PSNR close to Gram-2 while favoring noise recovery at a substantial cost in FID. Reporting both cycles alongside generation metrics makes that cost visible.

\section*{Reproducibility}
Appendix~\ref{app:proofs} contains the proofs. We record per-seed metrics, image-wise errors and checkpoint hashes. The image replication scripts in \nolinkurl{analysis/roundtrip_cpu/} verify the final checkpoints and regenerate the comparison tables. Appendix~\ref{app:validation} describes the training and evaluation schedules.

\clearpage
{\small\bibliographystyle{unsrtnat}\bibliography{references}}

\clearpage
\appendix
\section{Proofs of Theoretical Results}\label{app:proofs}

\subsection{Proof of Proposition~\ref{prop:escape} (Inverse sensitivity)}
Under $\mu_\varepsilon = \mathcal{N}(0, I_T \oplus \varepsilon^2 I_N)$ and $Z=(Z_T,Z_N)\sim\mathcal{N}(0,I_D)$, the linear pair $F(z_T,z_N)=(z_T,\varepsilon z_N)$, $H(x_T,x_N)=(x_T,\varepsilon^{-1}x_N)$ gives $F_\#\mathcal{N}(0,I_D)=\mu_\varepsilon$ and $H(F(z))=z$ for all $z\in\R^D$, achieving zero in both terms for every $\lambda\ge 0$ and $\varepsilon>0$.

For part~(a), assume $F,H\in C^1(\R^D,\R^D)$ satisfy $H(F(z))=z$ on $\R^D$, with $F(z_T,z_N)=(a(z_T,z_N),\,c_0+B(z_T)z_N)$ and $P_N\Sigma_\theta P_N\preceq\kappa^2 I_N$ ($\codim\ge 1$). Because $\E[Z_N\mid Z_T]=0$ and $\Cov(Z_N\mid Z_T)=I_N$, the law of total covariance yields
\[
\kappa^2 I_N \;\succeq\; P_N\Sigma_\theta P_N \;=\; \Cov\bigl(c_0 + B(Z_T)\E[Z_N\mid Z_T]\bigr) + \E\bigl[B(Z_T)B(Z_T)^\top\bigr] \;=\; \E\bigl[B(Z_T)B(Z_T)^\top\bigr].
\]
Fix any unit vector $n\in N$. Taking the quadratic form with $n$ gives $\E\bigl[\|B(Z_T)^\top n\|_2^2\bigr] = n^\top \E[B(Z_T)B(Z_T)^\top] n \le \kappa^2$. Hence there exists $z_T^\star\in T$ such that $\|B(z_T^\star)^\top n\|_2 \le \kappa$, which implies $\sigma_{\min}(B(z_T^\star)) = \sigma_{\min}(B(z_T^\star)^\top) \le \kappa$. Differentiating $H(F(z))=z$ at $z^\star=(z_T^\star,0)$ by the chain rule gives $DH(F(z^\star))\,DF(z^\star)=I_D$, so $DF(z^\star)$ is invertible with upper block-triangular form on $T\oplus N$:
\[
DF(z_T^\star,0) \;=\; \begin{pmatrix} \partial_{z_T} a(z_T^\star,0) & \partial_{z_N} a(z_T^\star,0) \\ 0 & B(z_T^\star) \end{pmatrix}.
\]
Block upper-triangular invertibility forces both diagonal blocks $\partial_{z_T} a(z_T^\star,0)$ and $B(z_T^\star)$ to be invertible, and the $(N,N)$ block of $DF(z^\star)^{-1} = DH(F(z^\star))$ is $B(z_T^\star)^{-1}$. Because the operator norm of a matrix is at least the operator norm of any sub-block,
\[
\sup_{x\in\R^D}\|DH(x)\|_{\mathrm{op}} \;\ge\; \|DH(F(z^\star))\|_{\mathrm{op}} \;\ge\; \|B(z_T^\star)^{-1}\|_{\mathrm{op}} \;=\; \frac{1}{\sigma_{\min}(B(z_T^\star))} \;\ge\; \frac{1}{\kappa}.
\]

For part~(b), let $F:\R^D\to\R^D$ be measurable and $H:\R^D\to\R^D$ be globally $L$-Lipschitz with $H(F(z))=z$. Let $\mu_N = \E[P_N F(Z)]$. If $\E[\|P_T F(Z)\|_2^2]\le M^2$ and $\E[\|P_N F(Z)-\mu_N\|_2^2]=\mathrm{tr}(P_N\Sigma_\theta P_N)\le (\codim)\varepsilon^2$, Markov's inequality on each event ($\le 1/4$ each) implies that with probability at least $1/2$, $F(Z)$ lies in $S_\varepsilon := \{x\in\R^D : \|P_T x\|_2\le 2M,\; \|P_N x-\mu_N\|_2\le 2\sqrt{\codim}\,\varepsilon\}$. For $\varepsilon\le M/\sqrt{\codim}$, the $d$-ball $B_T(0,2M)$ can be covered by at most $(6M/r_\varepsilon)^d$ $d$-balls of radius $r_\varepsilon := 2\sqrt{\codim}\,\varepsilon$, so $S_\varepsilon$ is covered by the same number of $D$-balls $B(c_j, \sqrt{2}\,r_\varepsilon)$. If $F(z)\in B(c_j, \sqrt{2}\,r_\varepsilon)$, then $\|z - H(c_j)\|_2 = \|H(F(z)) - H(c_j)\|_2 \le \sqrt{2}\,L r_\varepsilon$, so $F^{-1}(B(c_j,\sqrt{2}\,r_\varepsilon))\subseteq B(H(c_j),\sqrt{2}\,L r_\varepsilon)$. Since the standard Gaussian density on $\R^D$ is at most $(2\pi)^{-D/2}$, each preimage ball has probability at most $(2\pi)^{-D/2}\omega_D(\sqrt{2}\,L r_\varepsilon)^D$. Summing over the cover gives $\tfrac{1}{2}\le \Pr(F(Z)\in S_\varepsilon)\le C_{D,d} M^d L^D \varepsilon^{\codim}$, whence $L \ge (2 C_{D,d} M^d)^{-1/D}\varepsilon^{-(\codim)/D}\to\infty$ as $\varepsilon\to 0$. \qed

\subsection{Proof of Theorem~\ref{thm:obs} (Normal-Floor Wasserstein Lower Bound)}
Let $m=\codim=\dim N$. Because orthogonal projection $P_N:\R^D\to N$ is $1$-Lipschitz, optimal transport pushforward contraction yields $\Wtwo(p_\theta,p_{\mathrm{data}}) \ge \Wtwo((P_N)_\# p_\theta,\, (P_N)_\# p_{\mathrm{data}})$. Let $\Sigma^N_\theta = P_N\Sigma_\theta P_N \succeq \kappa^2 I_N$ and $\Sigma^N_{\mathrm{data}} = P_N\Sigma_{\mathrm{data}}P_N \preceq \varepsilon^2 I_N$. By Gelbrich's theorem~\citep{gelbrich1990formula} on $\Wtwo$ between measures with finite second moments,
\[
\Wtwo\bigl((P_N)_\# p_\theta,\, (P_N)_\# p_{\mathrm{data}}\bigr)
\;\ge\; \|\mu^N_\theta - \mu^N_{\mathrm{data}}\|_2^2 + \mathfrak{B}^2(\Sigma^N_\theta,\, \Sigma^N_{\mathrm{data}})
\;\ge\; \mathfrak{B}^2(\Sigma^N_\theta,\, \Sigma^N_{\mathrm{data}}),
\]
where $\mathfrak{B}(\Sigma_1,\Sigma_2) = (\mathrm{tr}\,\Sigma_1 + \mathrm{tr}\,\Sigma_2 - 2\,\mathrm{tr}(\Sigma_2^{1/2}\Sigma_1\Sigma_2^{1/2})^{1/2})^{1/2}$ is the Bures metric on positive semidefinite matrices. By the triangle inequality for $\mathfrak{B}$ against the zero matrix ($\mathfrak{B}(\Sigma,0)=\sqrt{\mathrm{tr}\,\Sigma}$) and $\mathrm{tr}\,\Sigma^N_\theta \ge m\kappa^2 \ge m\varepsilon^2 \ge \mathrm{tr}\,\Sigma^N_{\mathrm{data}}$,
\[
\mathfrak{B}(\Sigma^N_\theta,\, \Sigma^N_{\mathrm{data}})
\;\ge\; \sqrt{\mathrm{tr}\,\Sigma^N_\theta} - \sqrt{\mathrm{tr}\,\Sigma^N_{\mathrm{data}}}
\;\ge\; \sqrt{m}\,(\kappa - \varepsilon) \;\ge\; 0.
\]
Squaring gives~\eqref{eq:w2_floor}. Finally, if $p_\theta = \nu_T \otimes \mathcal{N}(0,\kappa^2 I_N)$ and $p_{\mathrm{data}} = \nu_T \otimes \mathcal{N}(0,\varepsilon^2 I_N)$, coupling the tangent coordinate identically ($X_T = Y_T\sim\nu_T$) and scaling the normal coordinate ($X_N = (\kappa/\varepsilon)Y_N$ for $\varepsilon>0$, or $Y_N=0$) gives $\Wtwo(p_\theta,p_{\mathrm{data}})\le m(\kappa-\varepsilon)^2$, matching the lower bound with equality. \qed

\subsection{Proof of Theorem~\ref{thm:pareto} and Corollary~\ref{cor:attr} (Exact Pareto Frontier)}
Let $F = U\Sigma V^\top$ be a singular value decomposition of $F$ with ordered singular values $\sigma_1\ge\dots\ge\sigma_D\ge 0$, and let $s_1=\dots=s_d=1$, $s_{d+1}=\dots=s_D=\varepsilon$ be the ordered singular values of $\Sigma_{\mathrm{data}}^{1/2} = I_T\oplus\varepsilon I_N$ (since $\varepsilon<1$). Because $F_\#\mathcal{N}(0,I_D) = \mathcal{N}(0, FF^\top)$, the Gaussian Wasserstein-2 distance is
\[
G \;=\; \mathrm{tr}(FF^\top) + \mathrm{tr}(\Sigma_{\mathrm{data}}) - 2\,\mathrm{tr}\bigl(\Sigma_{\mathrm{data}}^{1/2}FF^\top\Sigma_{\mathrm{data}}^{1/2}\bigr)^{1/2}
\;=\; \sum_{k=1}^D \sigma_k^2 + \sum_{k=1}^D s_k^2 - 2\sum_{k=1}^D \sigma_k(\Sigma_{\mathrm{data}}^{1/2}F).
\]
By von Neumann's trace inequality, $\sum_{k=1}^D \sigma_k(\Sigma_{\mathrm{data}}^{1/2}F) \le \sum_{k=1}^D s_k \sigma_k$, whence
\begin{equation}\label{eq:g_lower}
G \;\ge\; \sum_{k=1}^D (\sigma_k - s_k)^2 \;\ge\; \sum_{i=d+1}^D (\sigma_i - \varepsilon)^2.
\end{equation}
Next, set $X := V^\top Z = (X_1,\dots,X_D)^\top \sim \mathcal{N}(0,I_D)$, so $Z = \sum_{k=1}^D X_k v_k$ and $FZ = \sum_{k=1}^D \sigma_k X_k u_k$, where $\{u_k\}$ and $\{v_k\}$ are the columns of $U$ and $V$. By orthogonality of $V$,
\[
C \;=\; \E\bigl[\|H(FZ) - Z\|_2^2\bigr] \;=\; \sum_{k=1}^D \E\Bigl[\bigl(v_k^\top H(FZ) - X_k\bigr)^2\Bigr] \;\ge\; \sum_{i=d+1}^D \E\Bigl[\bigl(v_i^\top H(FZ) - X_i\bigr)^2\Bigr].
\]
Fix $i\in\{d+1,\dots,D\}$ and condition on $X_{-i} := (X_k)_{k\neq i}$. As a scalar function of $x\in\R$, $g_i(x) := v_i^\top H\bigl(\sigma_i x u_i + \sum_{k\neq i}\sigma_k X_k u_k\bigr)$ satisfies $|g_i(x) - g_i(x')| \le \|H(\sigma_i x u_i+\dots) - H(\sigma_i x' u_i+\dots)\|_2 \le L\sigma_i |x - x'|$, so $g_i$ is $L\sigma_i$-Lipschitz. Letting $X_i'\sim\mathcal{N}(0,1)$ be an independent copy of $X_i$ (also independent of $X_{-i}$),
\[
\Var\bigl(g_i(X_i)\mid X_{-i}\bigr) \;=\; \tfrac{1}{2}\,\E\bigl[(g_i(X_i) - g_i(X_i'))^2 \mid X_{-i}\bigr] \;\le\; \tfrac{1}{2}\,(L\sigma_i)^2\,\E\bigl[(X_i - X_i')^2\bigr] \;=\; (L\sigma_i)^2.
\]
Let $\tau_i^2 := \Var(g_i(X_i)\mid X_{-i}) \le (L\sigma_i)^2$. Since $\Var(X_i\mid X_{-i}) = 1$ and $|\Cov(g_i(X_i), X_i\mid X_{-i})|\le \tau_i$ by Cauchy--Schwarz,
\[
\E\bigl[(g_i(X_i) - X_i)^2 \mid X_{-i}\bigr] \;\ge\; \Var\bigl(g_i(X_i) - X_i \mid X_{-i}\bigr) \;\ge\; \tau_i^2 - 2\tau_i + 1 \;=\; (1 - \tau_i)^2 \;\ge\; (1 - L\sigma_i)_+^2.
\]
Taking expectations over $X_{-i}$ and summing over $i=d+1,\dots,D$ gives
\begin{equation}\label{eq:c_lower}
C \;\ge\; \sum_{i=d+1}^D (1 - L\sigma_i)_+^2.
\end{equation}
Now define vectors $a,b\in\R^m$ ($m = \codim$) with entries $a_{i-d} = (1 - L\sigma_i)_+$ and $b_{i-d} = L|\sigma_i - \varepsilon|$ for $i=d+1,\dots,D$. From~\eqref{eq:g_lower}--\eqref{eq:c_lower}, $\sqrt{C}\ge\|a\|_2$ and $L\sqrt{G}\ge\|b\|_2$. For every $\sigma_i\ge 0$, $a_{i-d} + b_{i-d} \ge (1 - L\sigma_i) + L(\sigma_i - \varepsilon) = 1 - L\varepsilon > 0$. By Minkowski's triangle inequality and Cauchy--Schwarz in $\R^m$,
\[
\sqrt{C} + L\sqrt{G} \;\ge\; \|a\|_2 + \|b\|_2 \;\ge\; \|a + b\|_2 \;\ge\; \frac{1}{\sqrt{m}}\sum_{j=1}^m (a_j + b_j) \;\ge\; \sqrt{m}\,(1 - L\varepsilon),
\]
proving~\eqref{eq:pareto}. When $F_\kappa = I_T\oplus\kappa I_N$ and $H_L = I_T\oplus L I_N$ with $\kappa\in[\varepsilon,1/L]$ and $L\ge 1$ (note $\Lip(H_L)=\max(1,L)=L$), direct calculation gives $G=m(\kappa-\varepsilon)^2$ and $C=m(1-L\kappa)^2$, so $\sqrt{C}+L\sqrt{G} = \sqrt{m}[(1-L\kappa)+L(\kappa-\varepsilon)]=\sqrt{m}(1-L\varepsilon)$.

\paragraph{Proof of Corollary~\ref{cor:attr}.}
Write $g = \sqrt{G}\ge 0$ and $c = \sqrt{C}\ge 0$. By Theorem~\ref{thm:pareto}, every linear $F$ and $L$-Lipschitz $H$ satisfy $c \ge (\sqrt{m}(1-L\varepsilon) - L g)_+$. Minimizing $g^2 + \lambda c^2$ subject to $c \ge \sqrt{m}(1-L\varepsilon) - L g$ gives stationary condition $2g - 2\lambda L(\sqrt{m}(1-L\varepsilon)-Lg)=0$, i.e.\ $g^\star = \sqrt{m}\,\frac{\lambda L(1-L\varepsilon)}{1+\lambda L^2} = \sqrt{m}(\kappa^\star(\lambda,L)-\varepsilon)$ and $c^\star = \sqrt{m}(1 - L\kappa^\star(\lambda,L))$ with $\kappa^\star(\lambda,L)=\frac{\varepsilon+\lambda L}{1+\lambda L^2}\in(\varepsilon,1/L)$. By Theorem~\ref{thm:pareto}'s tightness statement, the linear pair $(F_{\kappa^\star}Q, Q^\top H_L)$ attains $(G^\star,C^\star)=((g^\star)^2,(c^\star)^2)$ for every $Q\in O(D)$ (since $(F_{\kappa^\star}Q)(F_{\kappa^\star}Q)^\top = F_{\kappa^\star}^2$ and $\|(Q^\top H_L)(F_{\kappa^\star}Q) - I_D\|_F^2 = \|H_L F_{\kappa^\star}-I_D\|_F^2$).
To see uniqueness of the scales, repeat the conditional variance argument on every coordinate, including the tangent coordinates. For general ordered target scales $s_i>0$, this gives
\[
 G+\lambda C\ \ge\ \sum_i\left[(\sigma_i-s_i)^2+\lambda(1-L\sigma_i)_+^2\right].
\]
Each summand is strictly convex. Its unique minimizer is $s_i$ if $Ls_i\ge1$, and $(s_i+\lambda L)/(1+\lambda L^2)$ otherwise. These choices preserve order and simultaneous equality follows by diagonal transport with inverse gains $\min(L,1/\sigma_i)$. In the two-block case the strict gap between the two optimal scales forces alignment of their left singular subspaces with $T$ and $N$ by the equality condition in the trace inequality. On a normal left singular vector $u_i$, a linear inverse must minimize $\|\kappa^\star B u_i-v_i\|^2$ subject to $\|Bu_i\|\le L$. Since $\kappa^\star L<1$, this forces $Bu_i=L v_i$, proving saturation. \qed

\subsection{Proof of Proposition~\ref{prop:boundary} (Boundary Localization)}
For $x_0\sim\mathcal{N}(0,I_T\oplus\varepsilon^2 I_N)$ ($0<\varepsilon<1$) and independent $\epsilon\sim\mathcal{N}(0,I_D)$, $z_r=(1-r)x_0+r\epsilon$ is centered Gaussian with covariance $\sigma_\parallel^2(r)I_T \oplus \sigma_\perp^2(r)I_N$, where $\sigma_\parallel^2(r)=(1-r)^2+r^2\ge \tfrac{1}{2}$ and $\sigma_\perp^2(r)=(1-r)^2\varepsilon^2+r^2$. Differentiating gives $\frac{\mathrm{d}}{\mathrm{d}r}\sigma_\perp^2(r)=2(1+\varepsilon^2)r - 2\varepsilon^2$, which is negative on $[0,r_0)$ and strictly positive on $(r_0,1]$ for $r_0 := \frac{\varepsilon^2}{1+\varepsilon^2}\in(0,1)$. Hence $\sigma_\perp(r)$ attains its global minimum $\frac{\varepsilon}{\sqrt{1+\varepsilon^2}} < \varepsilon < 1/L$ at $r_0$, satisfies $\sigma_\perp(r)\le\varepsilon < 1/L$ on $[0,r_0]$, and increases strictly and continuously from $\sigma_\perp(r_0)<1/L$ to $\sigma_\perp(1)=1 > 1/L$ on $[r_0,1]$, yielding a unique root $r_{\mathrm{crit}}(L)\in(r_0,1)$ of $\sigma_\perp(r)=1/L$. The upper root is $r_{\rm crit}=(\varepsilon^2+\sqrt{(1+\varepsilon^2)/L^2-\varepsilon^2})/(1+\varepsilon^2)$, giving the stated expansion for fixed $L$. Because $L\ge\sqrt{2}$, $L\,\sigma_\parallel(r)\ge \sqrt{2}\cdot\tfrac{1}{\sqrt{2}}=1$ for every $r\in[0,1]$, so tangent coordinates always achieve zero generation and round-trip error ($\beta_\parallel(r)=1/\sigma_\parallel(r)\le L$). On normal coordinates, applying the scalar minimization in the proof of Corollary~\ref{cor:attr} with target standard deviation $\sigma_\perp(r)$ yields $G^\star(r)=C^\star(r)=0$ iff $L\,\sigma_\perp(r)\ge 1$ (i.e.\ $r\ge r_{\mathrm{crit}}(L)$), and $G^\star(r)=(\codim)\bigl(\frac{\lambda L(1-L\sigma_\perp(r))}{1+\lambda L^2}\bigr)^2 > 0$ for all $r < r_{\mathrm{crit}}(L)$, which increases strictly as $\sigma_\perp(r)$ decreases on $(r_0, r_{\mathrm{crit}}(L))$. \qed

\subsection{Proof of Theorem~\ref{thm:r2d} (Nonlinear Co-Lipschitz Tube-Mass Bound)}
Set $B_\delta := B\cap B(0,R_\delta)$. By the union bound, $\Pr(Z\notin B_\delta)\le 2\delta$. For every $z\in B_\delta$, $\|G(z)\|_2\le \|G(z)-G(0)\|_2+\|G(0)\|_2\le \Lambda R_\delta+\|G(0)\|_2 = M_\delta$. Fix $w\in[\rho/L, M_\delta]$ and cover $T_w\cap B(0,M_\delta)$ (where $T_w=\{x:\dist(x,\mathcal{M})\le w\}$) by $N(w)\le C_{\mathcal{M}}(M_\delta/w)^d$ balls $B(c_j,w)$. For any $z\in B_\delta$ such that $G(z)\in B(c_j,w)$, the round-trip hypothesis on $B$ and $L$-Lipschitzness of $H$ give
\[
\|z - H(c_j)\|_2 \;\le\; \|z - H(G(z))\|_2 + \|H(G(z)) - H(c_j)\|_2 \;\le\; \rho + L w \;\le\; 2Lw,
\]
since $w\ge\rho/L$. Thus $G^{-1}(B(c_j,w))\cap B_\delta \subseteq B(H(c_j), 2Lw)$. Because the standard normal density on $\R^D$ is bounded above by $(2\pi)^{-D/2}$, $\Pr(Z\in B(H(c_j),2Lw))\le (2\pi)^{-D/2}\omega_D(2Lw)^D$. Summing over $j=1,\dots,N(w)$ yields
\begin{equation*}
\begin{aligned}
\Pr\bigl(\dist(G(Z),\mathcal{M})\le w\bigr) &\;\le\; \Pr(Z\notin B_\delta) + \sum_{j=1}^{N(w)} \Pr\bigl(Z\in B(H(c_j),2Lw)\bigr)\\
&\;\le\; 2\delta + C_{\mathcal{M}}\Bigl(\frac{M_\delta}{w}\Bigr)^d (2\pi)^{-D/2}\omega_D(2Lw)^D,
\end{aligned}
\end{equation*}
which is~\eqref{eq:tube}. At $w^\star = ((\tfrac{1}{4}-2\delta)/K)^{1/(\codim)}$ (well-defined and positive since $\delta<1/8$ and $\codim\ge 1$), $\Pr(\dist(G(Z),\mathcal{M})\le w^\star)\le 1/4$. For any coupling $(X_\theta, X_0)$ of $G_\#\mathcal{N}(0,I_D)$ and $p_{\mathrm{data}}$ where $\Pr(\dist(X_0,\mathcal{M})>\varepsilon)\le 2\delta$, union bounding the complements shows that $\{\dist(X_\theta,\mathcal{M})>w^\star\}\cap\{\dist(X_0,\mathcal{M})\le\varepsilon\}$ has probability at least $1 - \tfrac{1}{4} - 2\delta = \tfrac{3}{4}-2\delta$ and forces $\|X_\theta-X_0\|_2 \ge \dist(X_\theta,\mathcal{M})-\dist(X_0,\mathcal{M}) \ge w^\star-\varepsilon > 0$, giving $\Wtwo(G_\#\mathcal{N}(0,I_D),p_{\mathrm{data}})\ge (\tfrac{3}{4}-2\delta)(w^\star-\varepsilon)^2$. \qed

\clearpage
\section{Additional validation and protocol details}\label{app:validation}
\TableTheoremMatrix
\paragraph{Matrix calculations.}
Table~\ref{tab:thm_matrix} shows the weight sweep and the unconstrained case. The stopping tolerance on the Frobenius change in $F$ was $10^{-13}$. The dimension sweep includes $D=d$, where $P_N=0$. At time $r=0.5$ in the endpoint sweep, the necessary normal inverse gain is approximately $1.998$, below the cap of four.

\paragraph{Synthetic training.}
Unless varied, the auxiliary weight is $0.15$ on synthetic data. The State grid is $\{0.075,0.1,0.15,0.2,0.25,0.3,0.5\}$. Each seed fixes the initialization, 4,096 training examples, minibatch stream and independent evaluation draws across arms at fixed $D,d$. We use AdamW with batch 256 for 1,400 steps, betas $(0.9,0.95)$ and weight decay $10^{-4}$. The learning rate warms up over 120 steps to $0.002$ and decays by cosine to $0.00002$. The auxiliary weight ramps linearly over 200 steps after step 150. The EMA decay changes from 0.90 to 0.985 after step 150. Each batch orders uniform time pairs, sets the first 128 gaps to zero and draws the last 38 pairs from $t\in[0.9,1]$, $r\in[0,0.1]$. We use one independent Rademacher probe per example to estimate $\mathrm{tr}(M)/D$ for the isotropic metric. Both this probe and the Gaussian smoothing probe use random streams separate from minibatch sampling.

\paragraph{Exact projected target.}
For sorted generated projections $y_{(i)}$ of size $n$ and target standard deviation $s=\|\Sigma_{\rm data}^{1/2}u\|$, put $a_i=\Phi^{-1}(i/n)$ for the standard normal CDF $\Phi$ and density $\phi$. Integrating the Gaussian quantile over each empirical bin gives
\[
 W_2^2=\frac1n\sum_i y_{(i)}^2+s^2
 -2s\sum_{i=1}^n y_{(i)}\big[\phi(a_{i-1})-\phi(a_i)\big].
\]
Subtracting $\bar y^2+(\widehat\sigma_y-s)^2$ with variance divisor $n$ gives the excess in Table~\ref{tab:Sliced}. Finite empirical samples can yield a positive excess even under Gaussian sampling.

\paragraph{Image training and evaluation.}
The shared autoencoder uses Adam, learning rate $0.0003$, batch 256 and 12,000 updates. Training-set channel moments standardize latents. SongUNet uses width 32, multipliers $(1,2,2)$ and two residual blocks per resolution. We train for 2,000 Adam updates of 128 examples, with betas $(0.9,0.95)$, peak learning rate $0.0015$, warmup over 15,000 examples and cosine decay. The auxiliary ramp spans 38,000 to 76,000 examples. The EMA half-life is the smaller of 51,000 and $5\%$ of the number of examples seen before the update, reaching about 12,800 at the last update. Times come from ordered logit-normal draws with underlying mean $-0.4$ and standard deviation one. Three quarters of the pairs are diagonal. The network acts on standardized $8\times8\times8$ latents. Evaluation uses equal intervals between $1$ and $0.002$, querying negative gaps in the reverse direction. Generation uses seeds 101 and 202. The noise cycle uses seed 777 and 2,048 draws per model. CPU spectra use the first twelve draws, float32 Jacobians and float64 singular value decomposition.

\subsection{Repeated image experiments and State calibration}\label{app:calibration}
\begin{table}[htbp]\centering\small
\caption{\textbf{Validation, noise recovery and local conditioning on CPU.} We average over three training seeds. The first two columns give RGB PSNR on the internal validation set. Each noise error averages 2,048 draws per seed. We compute the minimum and tenth percentile of the 512 singular values for each of twelve one-step forward Jacobians per seed, then average those statistics.}\label{tab:cpu_aux}
\begin{tabular*}{\linewidth}{@{\extracolsep{\fill}}lrrrrrr@{}}\toprule
Objective & Val $1+1$ & Val $8+8$ & $R_Z(1)$ & $R_Z(8)$ & $\sigma_{\min}$ & $q_{.10}$\\\midrule
Baseline & 7.33 & 19.95 & 0.891 & 0.133 & 0.0003 & 0.0574\\
Reverse path & 7.88 & 23.88 & 0.906 & 0.102 & 0.0005 & 0.0557\\
Half full & 10.34 & 25.39 & 0.669 & 0.080 & 0.0008 & 0.0775\\
Full & 11.93 & 26.46 & 0.477 & 0.063 & 0.0190 & 0.1542\\
State & 9.44 & 25.35 & 0.609 & 0.094 & 0.0018 & 0.1075\\
Gram-1 & 12.14 & 26.14 & 0.650 & 0.081 & 0.0006 & 0.0826\\
Gram-2 & 14.56 & 27.10 & 0.547 & 0.066 & 0.0006 & 0.1001\\
\bottomrule\end{tabular*}\end{table}

\begin{table}[htbp]\centering\small
\caption{\textbf{Apple GPU sensitivity check.} Mean and sample standard deviation over three training seeds on MPS. Reconstruction uses the same 10,000 official test images as Table~\ref{tab:cpu_main}. Lower noise error indicates better noise recovery.}\label{tab:repeat}
\begin{tabular*}{\linewidth}{@{\extracolsep{\fill}}lrrrrr@{}}\toprule
Objective & Test $1+1$ & Test $8+8$ & FID & Recall (\%) & $R_Z(1)$\\\midrule
Full & $12.38\pm1.67$ & $25.54\pm0.23$ & $127.66\pm2.09$ & $1.79\pm0.26$ & $0.482\pm0.019$\\
State & $10.08\pm1.76$ & $24.18\pm0.17$ & $124.62\pm2.51$ & $1.87\pm0.20$ & $0.601\pm0.022$\\
Gram-2 & $15.06\pm3.11$ & $26.55\pm0.16$ & $123.88\pm1.72$ & $1.52\pm0.39$ & $0.552\pm0.026$\\
\bottomrule\end{tabular*}\end{table}

\begin{table}[htbp]\centering\small
\caption{\textbf{Transfer of the validation-selected State weight.} Each pair shares a flow training seed on MPS. We use the weight chosen on seed 1 for both transfer seeds. The Gram-2 rows also contribute to Table~\ref{tab:repeat}.}\label{tab:calibration}
\begin{tabular*}{\linewidth}{@{\extracolsep{\fill}}llrrrrrr@{}}\toprule
Seed & Objective & Test $1+1$ & Test $8+8$ & FID & Recall (\%) & $R_Z(1)$ & $R_Z(8)$\\\midrule
2 & State $0.2$ & 17.78 & 25.85 & 151.88 & 0.78 & 0.184 & 0.068\\
2 & Gram-2 & 17.86 & 26.67 & 121.99 & 1.96 & 0.582 & 0.069\\
3 & State $0.2$ & 12.00 & 27.19 & 146.92 & 0.37 & 0.243 & 0.064\\
3 & Gram-2 & 11.72 & 26.36 & 124.31 & 1.21 & 0.544 & 0.069\\
\bottomrule\end{tabular*}\end{table}

\paragraph{Device comparison.}
We added the Apple GPU experiment after observing the primary CPU comparisons. We kept the same nominal hyperparameters and seed labels. Random draws and floating-point operations can differ across devices. The seed 1 Full and Gram-2 models come from the pilot described in Appendix~\ref{app:pilot}. We trained the other seven models on MPS and evaluated all nine on the same official images. The Inception implementation on MPS resizes inputs on CPU before applying the detector layers on the GPU. We use a common real-feature reference. We interpret the two blocks separately and make no distributional inference across devices.

\paragraph{Selection on one validation seed.}
We asked whether raising the State coefficient could reproduce the one-step reconstruction quality of Gram-2. We fixed the grid and selection rule after observing the primary CPU comparison, before training the additional weights or evaluating the other MPS seeds. For seed 1, we selected the State weight that minimized the absolute gap to Gram-2 on the internal validation set at one call each way, breaking ties in favor of the smaller weight. For weights $0.025$, $0.05$, $0.10$, $0.20$, $0.40$, $0.80$ and $1.60$, the validation scores in order were $8.82$, $10.30$, $12.63$, $16.77$, $20.20$, $23.42$ and $26.59$~dB. The target was $15.77$~dB. The closest grid point, $0.20$, still overshot the target by roughly one decibel.

\paragraph{Transfer to two other seeds.}
Table~\ref{tab:calibration} reports both cycles and generation metrics at this weight for seeds 2 and 3. At eight steps per direction the PSNR differences have opposite signs, $+0.82$ and $-0.83$~dB for Gram-2 minus State. At one step, Gram-2 has lower per-image MSE on $43.16\%$ and $37.82\%$ of the test images, respectively. In the first pair this fraction is below half even though Gram-2 has slightly higher pooled PSNR. A change in average squared error need not have the same sign as a majority vote over images. Relative to Gram-2, the selected State weight improves noise recovery at a cost in FID and recall on both transfer seeds.

\paragraph{Training cost.}
Median elapsed time per CPU run was $42.3$ minutes for Full, $42.3$ for State and $53.9$ for Gram-2. On MPS the corresponding medians were $9.2$, $10.3$ and $12.1$ minutes. These timings cover the three fixed-weight seeds per device, using one CPU thread per CPU model. Concurrent jobs and snapshot schedules varied. The figures describe the resources used here and cannot establish an isolated hardware speed ratio.

\clearpage
\subsection{Original internal validation study}\label{app:pilot}
Tables~\ref{tab:Held} and~\ref{tab:Spectrum} describe the initial six MPS models trained with seed 1. The Full and Gram-2 checkpoints also appear in Table~\ref{tab:repeat}. We retain these validation results to document image-level variation and sensitivity to the set of spectral probes. The autoencoder alone gives $30.36$~dB on this split. Generation metrics here use the original evaluation records.

\TableHeld

\begin{figure}[!htbp]
\centering
\includegraphics[width=.87\linewidth]{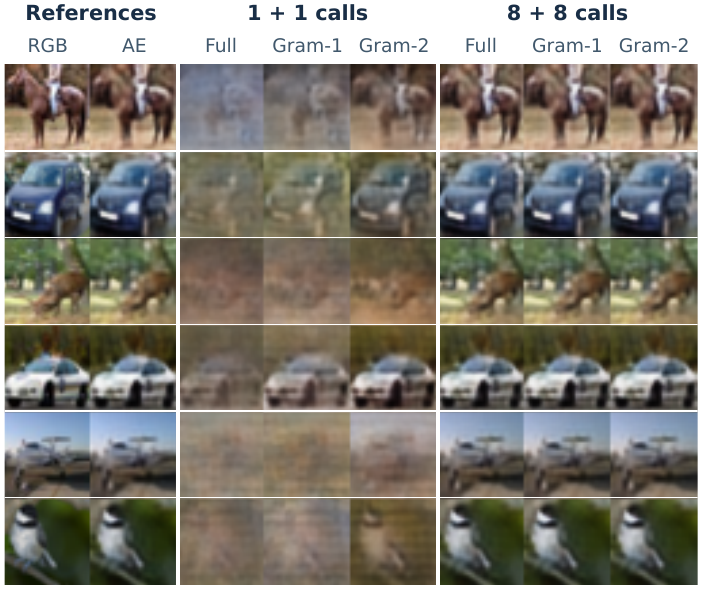}
\caption{\textbf{Reconstructions in archive order.} The first six validation images, their autoencoder reconstructions and two cycle budgets from the same EMA checkpoints. The display range is fixed. At the shorter budget, color and contrast can change substantially even when the main shapes remain visible.}
\label{fig:examples}
\end{figure}

\paragraph{Effect of the evaluation budget.}
With one call each way, Gram-2 improves on Full by $2.86$~dB (paired image bootstrap 95\% interval $[2.80,2.91]$). With eight calls each way the gain is $0.88$~dB ($[0.83,0.93]$). For Gram-1, the corresponding changes are $+0.36$ and $-0.02$~dB. For Gram-2, per-image MSE decreases for $98.46\%$ and $80.08\%$ of images, respectively. On the 2,952 images beyond the original 2,048-image evaluation subset, the gains are $2.85$ and $0.90$~dB. The intervals resample 5,000 paired image indices 10,000 times and use percentile endpoints. They condition on the trained networks and exclude training-seed variability. Figure~\ref{fig:examples} illustrates both budgets.

\paragraph{Role of negative time steps.}
The reverse-path control gains $4.74$~dB over baseline at eight steps each way. At one step each way it remains near baseline. This exposes a difference between learning to integrate shorter reverse intervals and learning to invert a single long jump.

\TableSpectrum

\paragraph{Spectra of the same EMA models.}
We materialize each $512\times512$ forward Jacobian with batched directional derivatives. Table~\ref{tab:Spectrum} compares the original six Gaussian inputs with six additional inputs evaluated on CPU. Full raises both the smallest singular value and the tenth percentile relative to baseline in both groups. Its mean minimum changes from $0.03795$ to $0.02227$ across groups, with a median of $0.01032$ in the second group. Gram-2 retains smaller minima alongside improved RGB reconstruction. Individual minima are sensitive to the probe set. The singular vectors have no known ground-truth tangent labels in these image latents.

\subsection{Earlier architecture sweep}
\TableCifarMain
\TableExactSVDAudit

\paragraph{Earlier experiments.}
Table~\ref{tab:cifar_main} compares earlier EMA evaluations using decoded autoencoder targets for reconstruction. Table~\ref{tab:svd_audit} uses the corresponding available training networks before EMA averaging. For the 512-dimensional baseline SongUNet, 30 shifted subspace iterations estimate a minimum of $0.4562$ where the full decomposition gives $0.0005$. For the unaugmented transformer the baseline tenth percentile is $0.4479$ and the mean data-side reverse norm is $2.71$. The value $4.37$ belongs to Full. No spectrum was measured for the short augmented transformer in this audit.
\end{document}